\documentclass[10pt,twocolumn,letterpaper]{article}

\usepackage{cvpr}              
\usepackage{multirow}
\definecolor{cvprblue}{rgb}{0.21,0.49,0.74}
\usepackage[pagebackref,breaklinks,colorlinks,allcolors=cvprblue]{hyperref}

\def\paperID{*****} 
\def\confName{CVPR}
\def\confYear{2026}

\title{RenderSync: Streaming FLAME-to-Gaussian Avatars with Renderer-Guided Audio-Driven Motion}

\author{
Mu-Ruei Tseng \quad Samir Patro \quad Xin Li\\
Texas A\&M University\\
College Station, TX, USA\\
{\tt\small \{mtseng, sam0505, xinli\}@tamu.edu}
}

\begin{document}
\maketitle
\begin{abstract}
Audio-driven face animation has recently benefited from advances in audio-to-motion modeling and photorealistic neural rendering. However, these components are often designed in isolation, making it difficult to construct modular systems that operate under strict streaming constraints. In this work, we present a streaming framework that bridges audio-driven FLAME motion prediction with 3D Gaussian avatar rendering. A causal audio encoder and motion predictor process speech in 40\,ms steps, with a configurable look-ahead (0--200\,ms) that trades latency for accuracy. To improve lip synchronization, a refinement module predicts residual corrections to the FLAME motion and is trained with supervision from rendered frames. This design keeps motion prediction in an explicit FLAME parameter space while keeping the Gaussian renderer frozen, allowing the same trained motion and refinement modules to be reused across identities without subject-specific fine-tuning. Our framework runs in real time on a single RTX 4090 GPU, with a real-time factor (RTF) at most 0.80 and an end-to-end latency of 72--272\,ms depending on the look-ahead, providing a practical solution for low-latency audio-driven avatar animation with explicit 3D motion control.
Code and video demonstrations are available at
\url{https://morris88826.github.io/RenderSync/}.
\end{abstract} 
\begin{table*}[t]
\centering
\small
\caption{Comparison of our method with related audio-driven talking-head models.}
\label{tab:method_overview}
\begin{tabular}{lccccc}
\toprule
Method & Input & Motion / geometry space & Renderer & Parametric motion & Streaming \\
\midrule
VASA-1~\cite{xu2024vasa} &
audio + img &
latent face code (DiT) &
2D video &
-- &
\checkmark \\

Ditto~\cite{li2025ditto} &
audio + img &
reenactment motion code (DiT) &
2D video &
-- &
\checkmark \\
OmniTalker~\cite{wang2025omnitalker} &
text + vid &
blendshape-based motion + DiT &
2D video &
-- &
\checkmark \\
\hline
GaussianTalker~\cite{yu2024gaussiantalker} &
audio + vid &
per-Gaussian offsets in 3DGS &
3DGS &
-- &
$\times$  \\

Audio-Plane~\cite{shen2025audio} &
audio + vid &
audio-conditioned Gaussian planes &
3DGS &
-- &
$\times$  \\
GaussianHeadTalk~\cite{agarwal2026gaussianheadtalk} &
audio + vid &
FLAME (expr + pose) &
3DGS (per-identity) &
FLAME &
$\times$ \\

SadTalker~\cite{zhang2023sadtalker} &
audio + img &
3DMM / FLAME-like coeffs &
2D / 3D-aware &
3DMM / FLAME &
$\times$ \\

\midrule
\textbf{Ours} &
audio + img &
FLAME (expr + pose) + residuals &
3DGS (one-shot, frozen) &
FLAME &
\checkmark \\
\bottomrule
\end{tabular}
\end{table*}

\section{Introduction}
The synthesis and animation of high-fidelity digital humans have emerged as a central challenge in visual computing, bridging the gap between generative AI and dynamic shape modeling. While \textbf{video-driven facial reenactment} has made great progress recently and achieved remarkable photorealism, it remains dependent on the availability of a continuous source video stream.
In contrast, \textbf{audio-driven 3D facial synthesis} enables the generation of expressive, interactive avatars from speech signals alone. This provides a more versatile alternative, serving as a photorealistic visual front-end for AI agents driven by Large Language Models (LLMs) and text-to-speech (TTS) systems.

However, translating one-dimensional acoustic signals into complex 3D geometric deformations remains challenging. The mapping from phonemes to facial shape is inherently ambiguous and requires precise temporal alignment to maintain perceptual realism. Furthermore, for interactive applications, these systems must operate under \textbf{strict streaming constraints}. Such settings require \textbf{causal} processing, where facial motion is generated using only past audio and, at most, a short bounded look-ahead. With little or no access to future signals, maintaining lip-sync accuracy and geometric stability becomes significantly more difficult. From a geometric perspective, this task can be viewed as recovering temporally consistent 3D facial deformations from ambiguous acoustic signals under causal constraints.

These challenges call for a framework that can \emph{resolve geometric ambiguities}, \emph{maintain lip synchronization}, and \emph{adhere to causal and efficient inference}. A key difficulty lies in the mismatch between parameter-space supervision and the final rendered geometry, where small errors in motion parameters can lead to noticeable visual artifacts~\cite{symeonidis2025visualspeaker}. This suggests that motion estimation should be guided not only by parametric losses but also by feedback from the rendered output, which acts as an implicit geometric constraint for refining motion trajectories. While traditional methods often treat motion prediction and rendering as isolated tasks \cite{Cudeiro2019CVPR, Fan2022FaceFormer}, recent approaches begin to couple them to improve synchronization \cite{Ye2023GeneFacePlus,peng2024synctalk}. However, these methods typically rely on non-causal architectures or offline optimization. These observations motivate a streaming formulation that couples explicit parametric motion prediction with renderer-level feedback.

Existing approaches can be broadly categorized based on how they represent and generate facial motion. Recent diffusion-based methods, such as VASA-1~\cite{xu2024vasa}, Ditto~\cite{li2025ditto}, and EchoMimic~\cite{chen2025echomimic}, generate photorealistic videos through implicit motion representations. Meanwhile, 3DGS-based methods, such as GaussianTalker~\cite{cho2024gaussiantalker} and Audio-Plane~\cite{shen2025audio} enable efficient photorealistic 
rendering. However, real-time throughput alone does not 
guarantee low streaming latency, as many methods rely on 
future context or large temporal windows.

Beyond the latency of non-causal architectures, existing systems typically entangle motion and rendering, complicating the design of a modular avatar. While 2D diffusion methods produce videos in model-specific latent spaces, many 3DGS talking-head methods directly predict the deformations of Gaussian points, which tightly couples the motion logic to a specific neural renderer. This lack of a standard parametric interface makes it difficult to reuse motion across different subjects or to integrate these models into standard 3D geometry pipelines. Recent FLAME-driven work~\cite{symeonidis2025visualspeaker} shows that a lip-reading loss on rendered 3DGS avatars improves mouth articulation. However, it relies on per-subject Gaussian avatars constructed from multi-view data and does not explicitly address low-latency streaming. These observations suggest that for a versatile streaming system, motion can be effectively represented in a standard 3D parametric model (e.g., FLAME~\cite{FLAME:SiggraphAsia2017}) and refined by a module trained with visual feedback from rendered frames, while employing a one-shot Gaussian renderer to eliminate the need for subject-specific optimization.

Following these observations, we introduce \textbf{RenderSync}, a streaming framework that separates FLAME-based motion prediction from a frozen, one-shot 3D Gaussian avatar renderer. Our architecture employs a causal streaming audio encoder that processes speech in 40\,ms steps, followed by a causal transformer (SA2F) that maps its features to a frame-aligned sequence of FLAME motion parameters, with a configurable look-ahead of 0--200\,ms that trades latency for accuracy. To resolve the geometric ambiguities inherent in such streaming mappings, we introduce a lightweight Renderer-Guided Refinement module. This module predicts residual updates to the FLAME trajectories and is trained with a lip-synchronization loss computed directly on the rendered 3DGS frames. At inference, it uses only audio that has already been received and adds no further look-ahead. By using the renderer as a source of visual feedback during training rather than an end-to-end black box, our framework improves spatio-temporal alignment and mouth articulation while preserving an explicit motion interface. RenderSync operates fully in streaming mode and runs in real time on a single RTX 4090 GPU (RTF $\leq$ 0.80, 72--272\,ms end-to-end latency depending on the look-ahead), providing a robust solution for low-latency, high-fidelity avatar animation. Our \textbf{main contributions} are as follows:
\begin{itemize}
\item \textbf{Causal streaming audio-to-FLAME prediction.}
We propose a modular streaming framework that predicts spatio-temporally aligned FLAME motion from causal audio features, enabling low-latency animation with a small, configurable look-ahead (0--200\,ms) that trades latency for lip-sync accuracy.
\item \textbf{Renderer-guided temporal refinement for geometry-consistent motion.}
We introduce a lightweight module that predicts residual corrections for FLAME trajectories. By leveraging lip-synchronization supervision from rendered Gaussian outputs during training, this module improves visual realism while keeping the underlying 3DGS avatar frozen, and needs only audio at inference.
\item \textbf{One-shot 3DGS talking heads without subject-specific training.} Because motion is expressed in FLAME, RenderSync can drive a pretrained, frozen one-shot Gaussian renderer (e.g., GAGAvatar~\cite{chu2024generalizable}) and animate a 3D Gaussian head from a single reference image. Prior audio-driven 3DGS methods train a per-subject model on video of the target person. RenderSync needs no subject-specific training or renderer fine-tuning, so it can be deployed immediately for new identities.
\end{itemize}
\begin{figure*}[t]
    \centering
    \includegraphics[width=\linewidth]{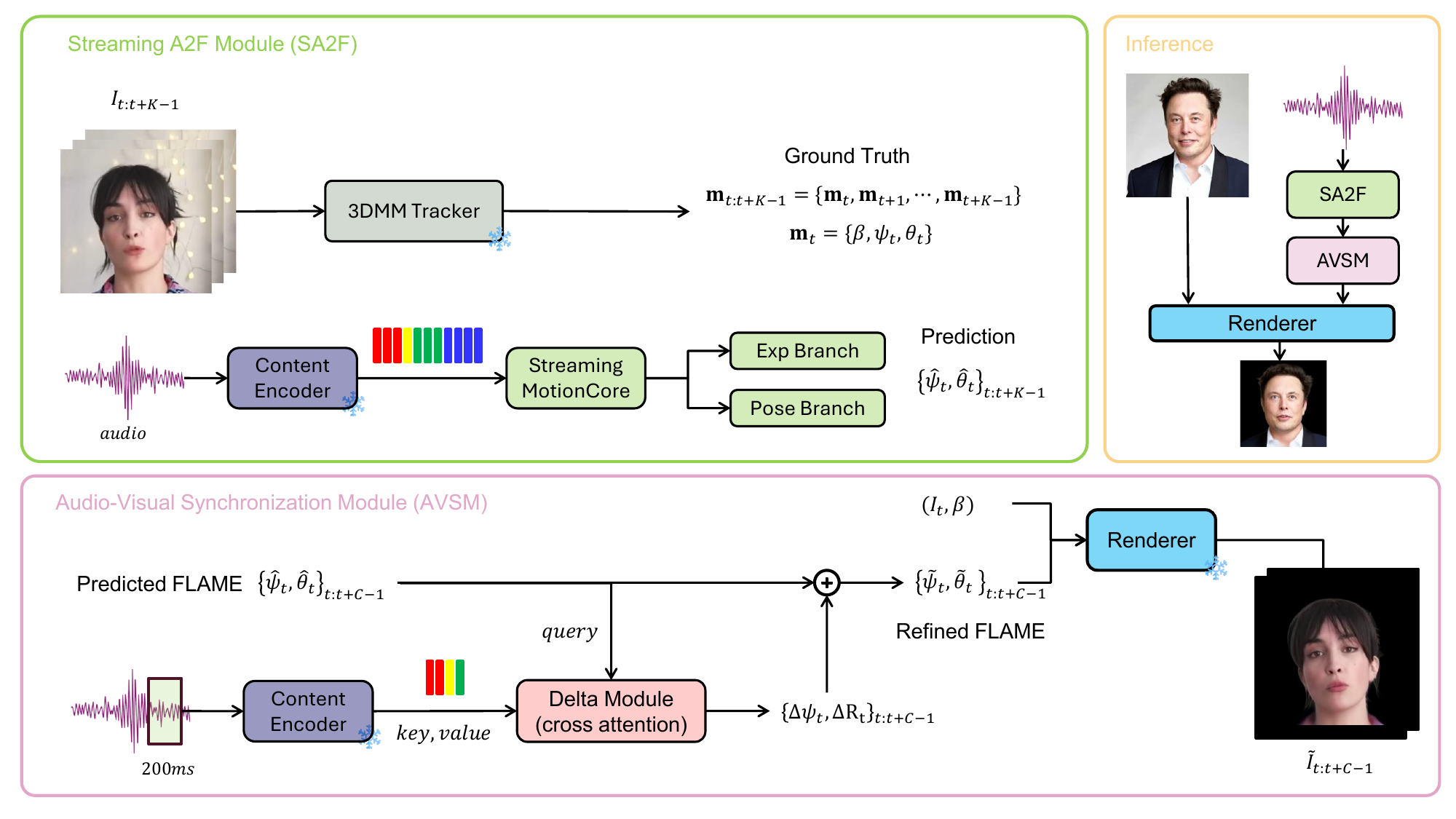}
    \caption{
    Overview of the proposed streaming audio-driven face animation framework (RenderSync).
    The Streaming Audio-to-FLAME (SA2F) module predicts FLAME motion parameters from streaming audio using a causal motion encoder. 
    The Audio-Visual Synchronization Module (AVSM) refines coarse motion through residual correction with audio guidance. 
    A fixed renderer converts the refined motion into photorealistic frames, enabling real-time streaming inference.
    }
    \label{fig:overview}
\end{figure*}
\section{Related work}
We organize related work based on how facial motion is represented and how motion prediction interacts with rendering under streaming constraints.

\textbf{Diffusion-based audio-driven talking faces.} 
A large body of recent work uses diffusion models to generate talking faces directly from audio and a reference image. VASA-1~\cite{xu2024vasa} builds a disentangled face latent space and trains a Diffusion Transformer to model holistic facial dynamics and head motion, producing high-quality portrait videos in real time. Ditto~\cite{li2025ditto} also employs a diffusion-based architecture but operates in a motion space extracted from a reenactment model, improving controllability and efficiency. EchoMimic~\cite{chen2025echomimic} and OmniTalker~\cite{wang2025omnitalker} further extend this line of work with additional conditioning signals such as landmarks or text prompts. These methods model motion in implicit latent spaces that are tightly coupled to their decoders. While effective for photorealistic synthesis, such representations lack explicit geometric structure and are not expressed in standard parametric face models such as FLAME. As a result, it is difficult to recover precise 3D facial deformations or reuse motion across different rendering pipelines.

\textbf{Geometry-based audio-driven face animation.} 
Another line of work predicts explicit 3D facial motion from audio. VOCA~\cite{Cudeiro2019CVPR} predicts vertex displacements of a FLAME template mesh, and EMOTE~\cite{danvevcek2023emotional} predicts FLAME expression and jaw pose parameters  using a lip-reading loss on rendered meshes. SadTalker~\cite{zhang2023sadtalker} drives a 2D image-warping renderer with predicted 3DMM coefficients, and VisualSpeaker~\cite{symeonidis2025visualspeaker} supervises mesh animation with a lip-reading loss on photorealistic 3DGS renders. These approaches provide explicit, interpretable, and reusable motion. However, most of them process the full sequence offline (e.g., EMOTE uses a bidirectional sequence model), so they do not naturally support low-latency streaming.

\textbf{3D Gaussian Splatting for talking heads.} 
3D Gaussian Splatting (3DGS) has emerged as an efficient alternative to NeRF-based rendering, enabling high-quality real-time synthesis. GaussianAvatars~\cite{qian2024gaussianavatars} and related methods learn person-specific Gaussian representations that preserve identity and appearance. Building on these representations, prior works explore audio-driven animation: GaussianTalker~\cite{cho2024gaussiantalker} directly deforms Gaussian primitives using audio features, and Audio-Plane~\cite{shen2025audio} introduces factorized audio-aware representations for finer control. While these methods achieve strong visual quality and real-time performance, they map audio signals directly to Gaussian parameters. This tightly couples motion prediction with the rendering representation and does not expose a reusable parametric motion interface, limiting geometric control and integration with standard 3D pipelines.  

Among prior 3DGS-based methods, GaussianHeadTalk~\cite{agarwal2026gaussianheadtalk} is the closest to our formulation because it predicts FLAME parameters from audio and renders them using a GaussianAvatars trained per identity. However, it relies on identity-specific training and mesh-space supervision, and is not designed for streaming or render-guided refinement. In contrast, our method employs a frozen, single-image-conditioned 3DGS renderer and introduces a renderer-guided refinement module that predicts residual updates to FLAME parameters and is trained with losses on rendered frames. Since the refinement operates in the FLAME parameter space rather than directly on pixels, it provides geometry-aware correction of streaming audio-to-FLAME trajectories without subject-specific retraining.

\textbf{Streaming and low-latency talking heads.} 
Several recent works explicitly focus on streaming and low-latency talking-head generation. VASA-1~\cite{xu2024vasa} and Ditto~\cite{li2025ditto} generate motion chunk by chunk over sliding windows with reduced inference steps to support real-time generation. These approaches demonstrate that audio-driven facial animation can be performed efficiently under practical latency constraints. However, most streaming methods operate in implicit motion spaces and do not incorporate explicit geometric representations or rendering-based feedback. This makes it more difficult to provide explicit 3D motion control and incorporate renderer-guided refinement in a reusable motion space.

\section{Method}
\subsection{Overview}
\label{sec:overview}
We address streaming audio-driven facial animation using a two-stage framework, as illustrated in Fig.~\ref{fig:overview}. Given a speech waveform $a$ and a reference image $v$, we aim to generate audio-aligned facial motion that can be rendered into photorealistic video. We represent motion using FLAME parameters and employ a pretrained 3DGS renderer.

Our approach consists of (1) a streaming audio-to-FLAME (SA2F) prediction stage and (2) a renderer-guided refinement stage that is trained with feedback from rendered frames. This design maintains modularity while addressing the mismatch between parameter-space prediction and visual appearance.

The SA2F module predicts an initial sequence of FLAME expression ($\psi_t$) and pose ($\theta_t$) parameters from audio chunks $(a_t)$. We do not explicitly predict camera transformation from audio. In our rendering setup, apparent head orientation and viewpoint are controlled by the camera transformation provided to the renderer, while the audio-driven module focuses on speech-related FLAME motion such as expression and jaw pose. During training and evaluation, the camera transformation is specified according to the rendering setting, as detailed in Sec.~\ref{sec:render_refine} and Sec.~\ref{sec:exp}. This separates audio-driven facial motion prediction from viewpoint control.

To correct visually noticeable errors after rendering, we develop a streaming refinement module that predicts residual updates. The refined FLAME sequence is rendered using a pretrained 3DGS avatar renderer to produce the final output. Overall, our framework decouples motion prediction and rendering while leveraging renderer-level feedback to refine geometry under streaming constraints.

\subsection{Streaming Audio-to-FLAME Module}
\label{sec:motion_predictor}

To extract streaming audio features for low-latency inference, we employ a pretrained speech content encoder~\cite{quamer2026tvtsyn}. The encoder is designed to capture linguistic content while suppressing speaker-specific variations, enabling robust speech-driven motion prediction. It transforms input waveforms into 512-dimensional frame-level (20\,ms, 50\,Hz) HuBERT-like embeddings~\cite{hsu2021hubert} using 1D convolution layers followed by multi-head self-attention and a vector-quantized (VQ) bottleneck. To maintain bounded latency and memory usage in streaming inference, we restrict the key-value (KV) cache to a fixed temporal window of 2 seconds.

The extracted frame-level audio features are then passed to a streaming motion backbone that aggregates temporal context and maps them to motion-aware representations for FLAME prediction. We adopt a lightweight transformer architecture, denoted as \textit{StreamingMotionCore}, which first linearly projects the 512-dimensional encoder features into a hidden space of dimension 256. The projected sequence is then processed by three streaming transformer stages with 2, 2, and 1 layers, respectively. All transformer layers use 4 attention heads, and operate with bounded left context only. We use rotary positional embeddings (RoPE)~\cite{su2024roformer} to encode temporal order. The final hidden states are projected to the output dimension and normalized before being fed to the FLAME prediction head.

Finally, the FLAME prediction head converts the motion features into FLAME parameters at the target frame rate. Since both the content encoder and motion backbone operate at 50\,Hz while our rendering is performed at 25\,Hz, we first apply a temporal convolution with kernel size 3 and stride 2 to downsample the hidden sequence. This operation reduces temporal redundancy while preserving streaming causality. Look-ahead is obtained by delaying the output: with a delay of $d$ frames, the motion for frame $t$ is predicted from audio up to frame $t+d$. We use $d \in \{0, 2, 5\}$ (0, 80, and 200\,ms); $d=0$ is strictly causal.

The downsampled features are then normalized and passed through three lightweight regression branches that separately predict facial expression, jaw pose, and eye pose parameters. The outputs of these branches are concatenated to form the final FLAME prediction at each time step:
\begin{equation}
\hat{\mathbf{m}}_t =
[\hat{\psi}_t;\,
\hat{\theta}^{\mathrm{jaw}}_t;\,
\hat{\theta}^{\mathrm{eye}}_t],
\end{equation}
where $\hat{\psi}_t$ denotes expression parameters and $\hat{\theta}^{\mathrm{jaw}}_t$ and $\hat{\theta}^{\mathrm{eye}}_t$ represent components of jaw and eye pose, respectively.

The entire SA2F module is trained to predict ground-truth FLAME parameters using direct parameter supervision. Specifically, given predicted motion $\hat{\mathbf{m}}_t$ and ground-truth motion $\mathbf{m}_t^{*}$, we optimize the following $\ell_1$ reconstruction loss:
\begin{equation}
\mathcal{L}_{\text{SA2F}}
=
\sum_t
\|\hat{\mathbf{m}}_t - \mathbf{m}_t^{*}\|_1.
\end{equation}

This stage learns a temporally stable mapping from audio to coarse facial motion, which serves as the initialization for the rendering-guided refinement described in the next section.

This first-stage prediction is optimized only with parameter-space supervision, and therefore may not fully capture the visual impact of small motion errors after rendering, especially around the mouth and jaw.

\subsection{Audio-Visual Synchronization Module}
\label{sec:render_refine}
Direct supervision in FLAME parameter space does not always reflect the visual impact of motion errors after rendering. The tracked FLAME parameters used for supervision are pseudo-ground-truth estimates obtained from video, and may contain tracking noise, temporal jitter, or mouth-shape estimation errors. 
Moreover, small errors in FLAME space can have non-uniform visual effects after rendering, especially around the mouth and jaw.

Inspired by prior work on audio-visual synchronization~\cite{prajwal2020lip, li2024latentsync}, we introduce an Audio-Visual Synchronization Module (AVSM) that refines the initial FLAME trajectory using rendering-guided supervision. AVSM acts as a renderer-guided residual regularizer in FLAME space. While SA2F is optimized to match tracked pseudo-ground-truth FLAME parameters, AVSM predicts residual corrections that are supervised by rendered audio-visual feedback, encouraging better visual alignment after rendering.

To estimate synchronization-aware motion corrections, AVSM uses a short causal temporal window of audio content features ending at each FLAME frame. During streaming inference, AVSM uses only the past 200\,ms of audio features up to the current output frame, without future audio look-ahead. This 200\,ms window follows the fixed Wav2Lip-style synchronization network, which evaluates audio-visual correspondence over a short synchronized audio-video segment during training. Therefore, this window is used for AVSM synchronization supervision, not future audio look-ahead.

Given the coarse motion sequence predicted by the SA2F module, residual motion updates are computed conditioned on both the initial FLAME trajectory and the corresponding audio features.
This refinement mechanism leverages cross-attention to align motion queries with relevant audio cues within the bounded synchronization window.

The refinement module is implemented as a stack of cross-attention layers. The initial FLAME trajectory is projected into a latent representation and serves as the \textit{query} sequence, while the pretrained audio content features are used as \textit{keys} and \textit{values}. Each cross-attention layer is followed by a feed-forward network and layer normalization to stabilize training. The final hidden representation is projected to predict residual FLAME parameter updates.

Formally, let $\{\hat{\psi}_t, \hat{\theta}_t\}$ denote the coarse FLAME prediction produced by the SA2F module. The AVSM predicts residual motion corrections conditioned on both the initial motion and aligned audio features:
\begin{equation}
\{\Delta \psi_t, \Delta \theta_t\}
=
g_{\omega}
(
\hat{\psi}_t,
\hat{\theta}_t,
\mathbf{a}_t
),
\end{equation}

where $\mathbf{a}_t$ represents the pretrained audio content features within the local temporal window associated with frame $t$.

The refined motion sequence is obtained by applying the predicted residual updates:
\begin{equation}
\tilde{\psi}_t
=
\hat{\psi}_t
+
\Delta \psi_t,
\qquad
\tilde{\theta}_t
=
\hat{\theta}_t
+
\Delta \theta_t.
\end{equation}

The refined FLAME parameters are then passed to the pretrained 3D Gaussian Splatting (3DGS) renderer~\cite{chu2024generalizable} to generate the corresponding video frames. Unlike Stage~1, which relies solely on parameter-space supervision, Stage~2 leverages rendered visual feedback to guide synchronization-aware refinement.

During Stage~2 training, we render the refined FLAME motion using the ground-truth camera transformation of the corresponding target frame. Since our model does not explicitly predict camera transformation from audio, using the ground-truth 3$\times$4 camera transformation during training reduces viewpoint discrepancies and ensures that image-level supervision focuses on facial motion refinement rather than camera-induced pixel misalignment. Formally, given the refined FLAME parameters and ground-truth camera transform $c^*_t$, the rendered frame is
\begin{equation}
\tilde{I}_t = \mathcal{R}(\tilde{\psi}_t, \tilde{\theta}_t; v, c_t^*),
\end{equation}
where $\mathcal{R}(\cdot)$ denotes the frozen avatar renderer and $v$ is the reference identity image.

\begin{figure*}[t]
    \centering
    \setlength{\tabcolsep}{1.5pt}
    \renewcommand{\arraystretch}{0}
    
    \vspace{0.15cm}
    \scalebox{0.9}{%
    \begin{tabular}{c c c c c c c}
        \multicolumn{1}{c}{Ref.\ image} &
        \multicolumn{5}{c}{Generated Frames} \\
        \vspace{2pt} \\
        \includegraphics[width=0.15\linewidth]{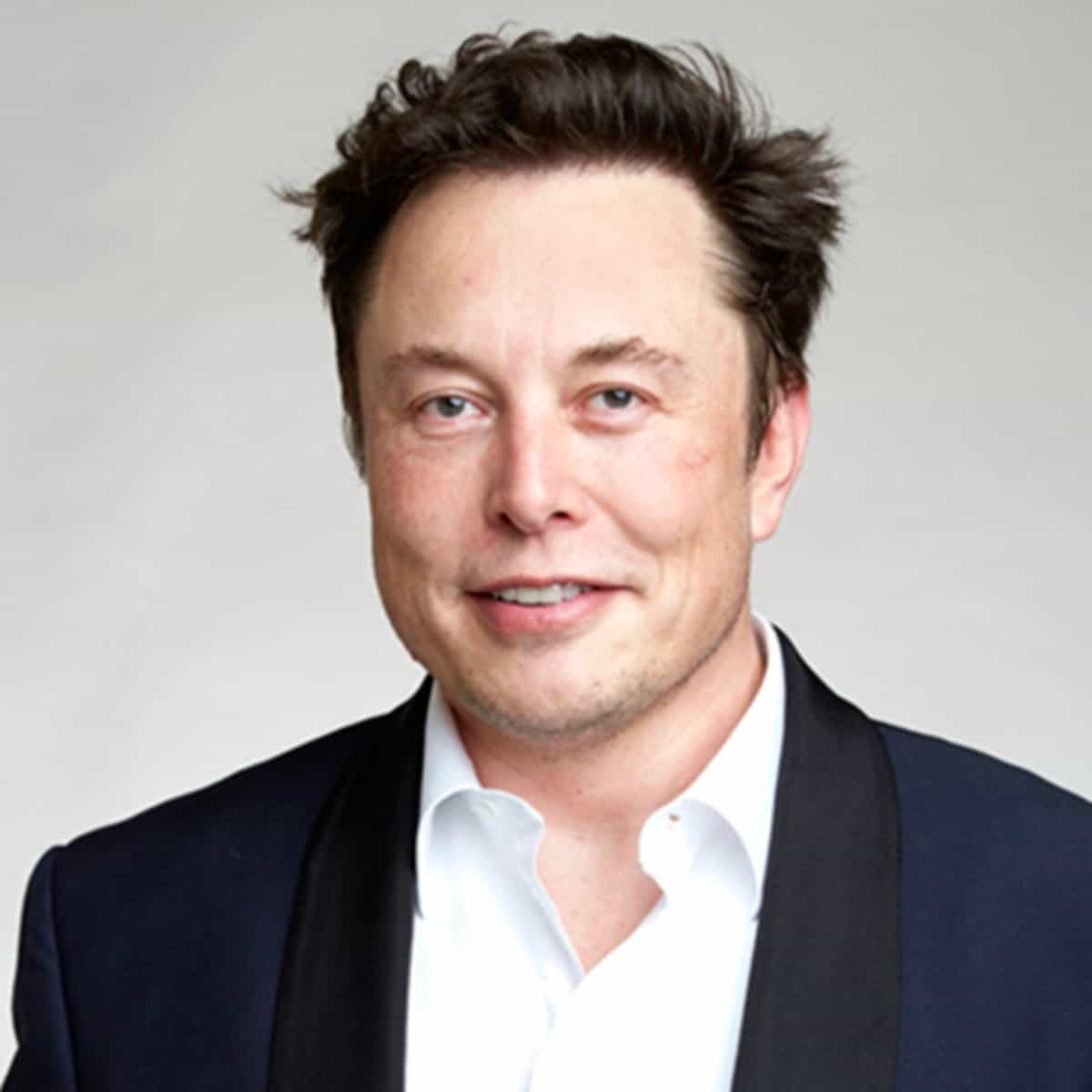} &
        \includegraphics[width=0.14\linewidth]{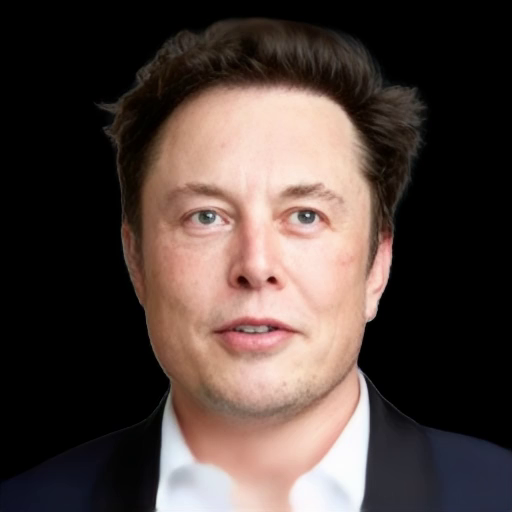} &
        \includegraphics[width=0.14\linewidth]{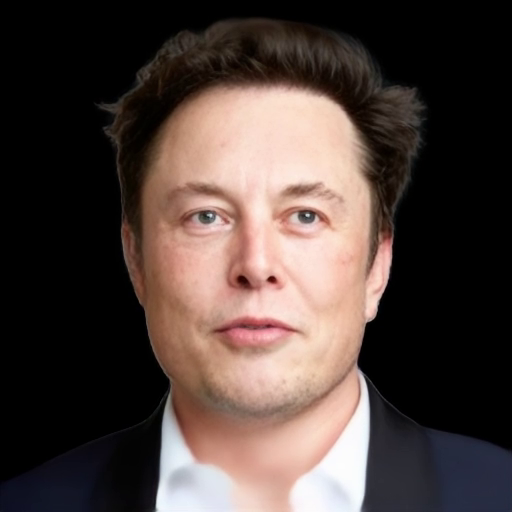} &
        \includegraphics[width=0.14\linewidth]{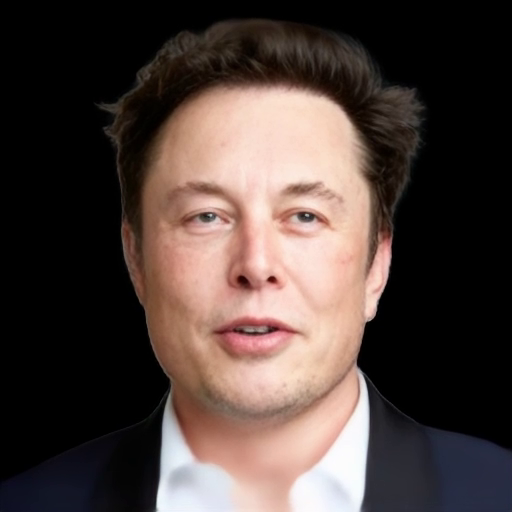} &
        \includegraphics[width=0.14\linewidth]{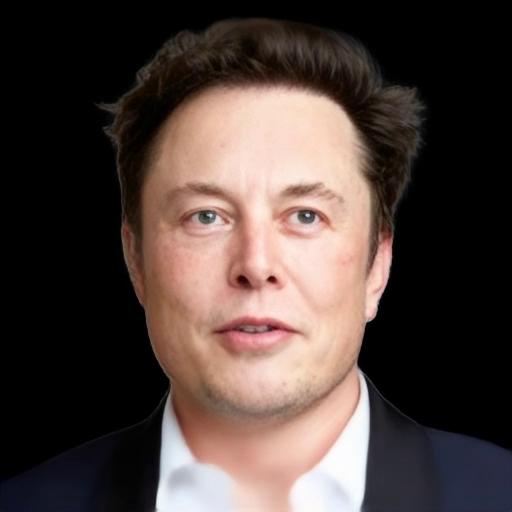} &
        \includegraphics[width=0.14\linewidth]{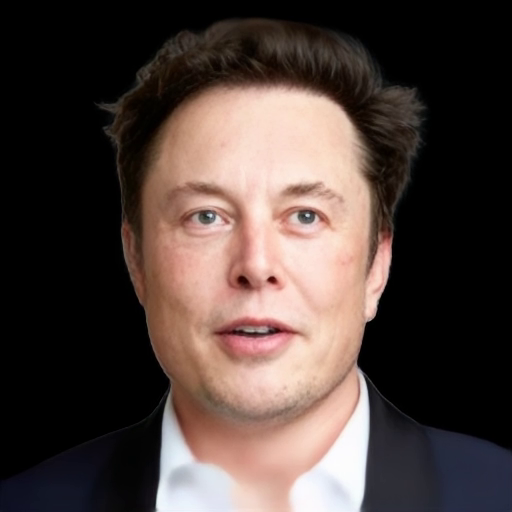} \\
        
        \includegraphics[width=0.15\linewidth]{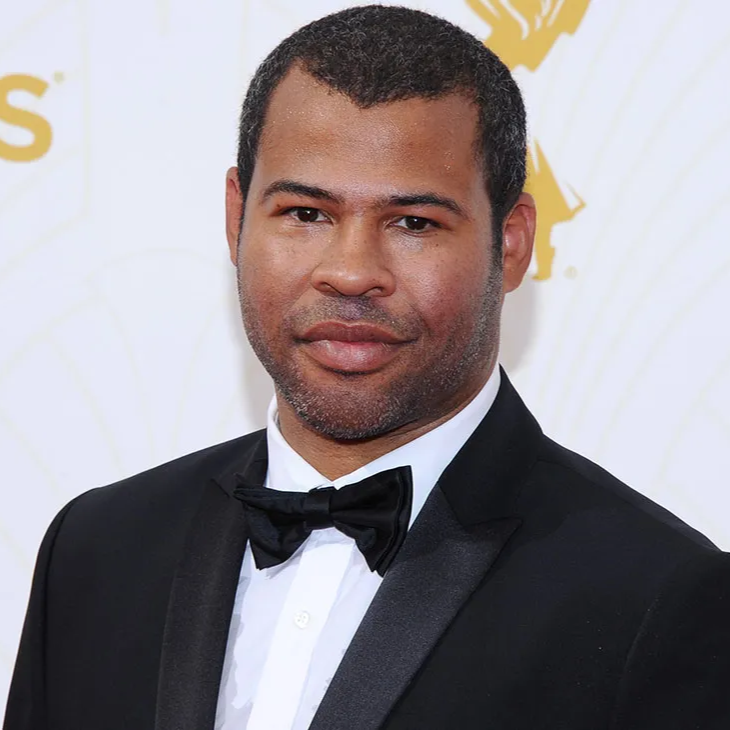} &
        \includegraphics[width=0.14\linewidth]{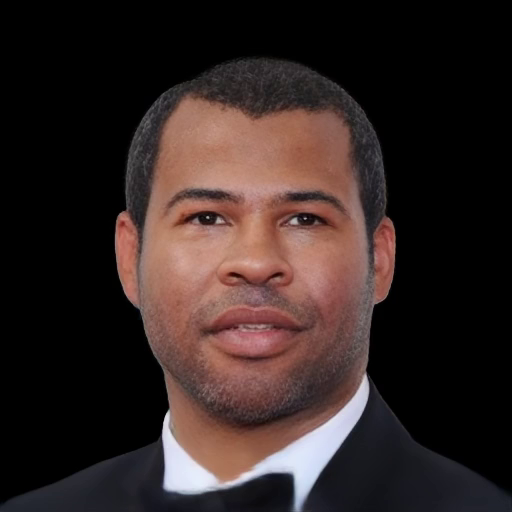} &
        \includegraphics[width=0.14\linewidth]{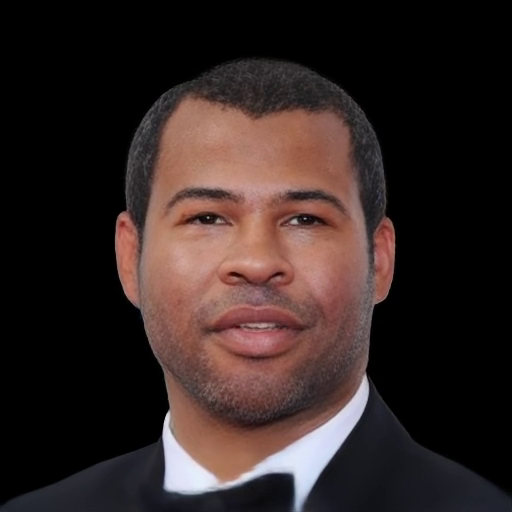} &
        \includegraphics[width=0.14\linewidth]{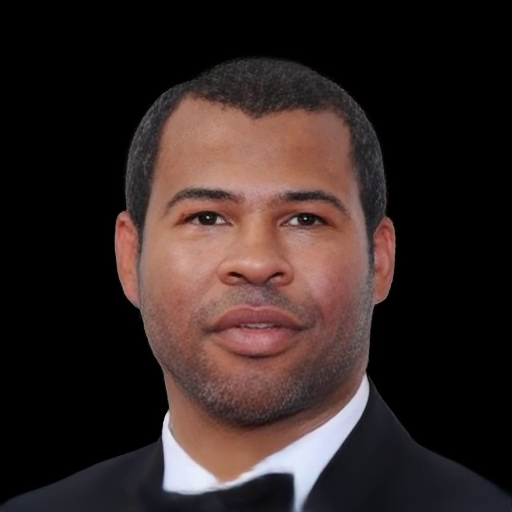} &
        \includegraphics[width=0.14\linewidth]{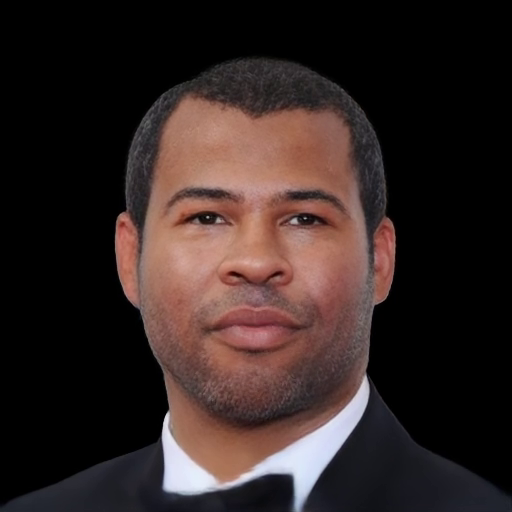} &
        \includegraphics[width=0.14\linewidth]{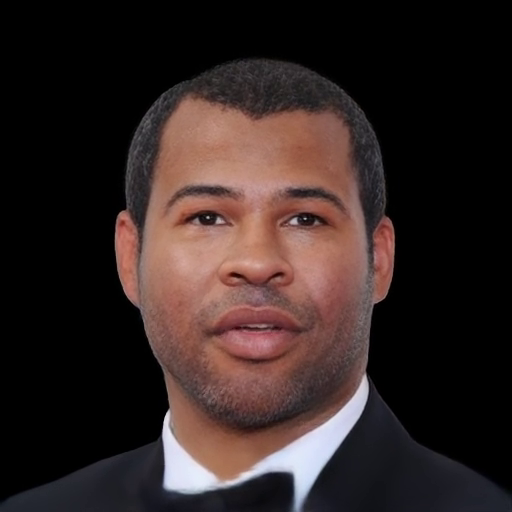} \\
        
        \includegraphics[width=0.15\linewidth]{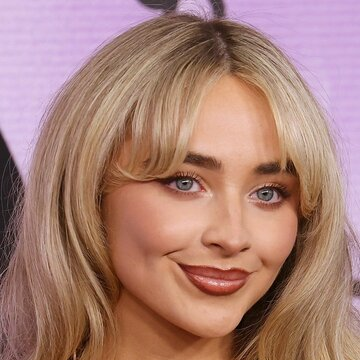} &
        \includegraphics[width=0.14\linewidth]{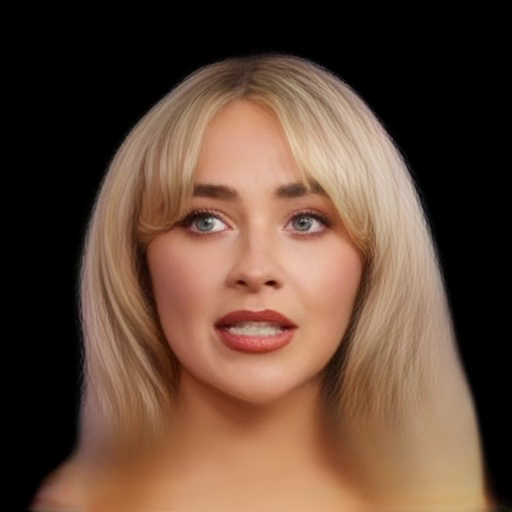} &
        \includegraphics[width=0.14\linewidth]{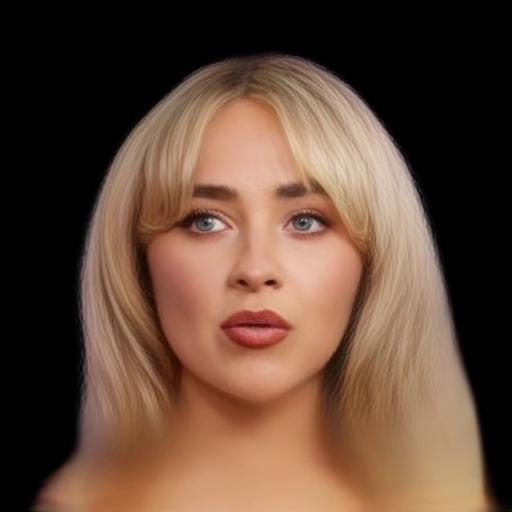} &
        \includegraphics[width=0.14\linewidth]{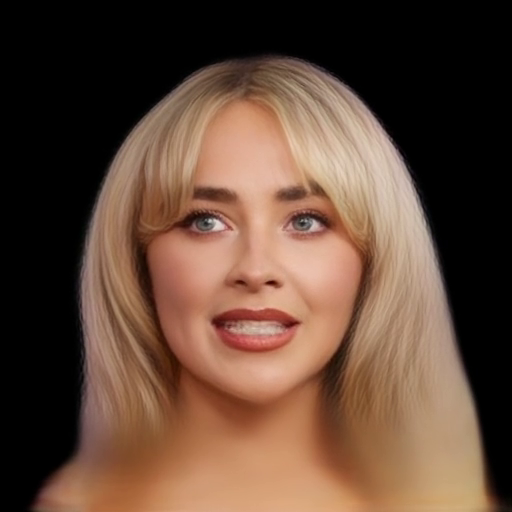} &
        \includegraphics[width=0.14\linewidth]{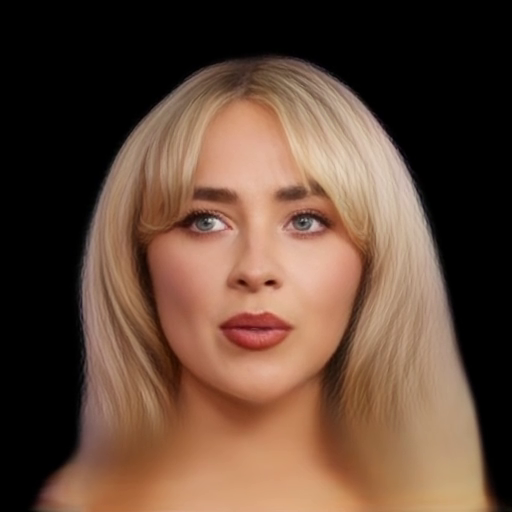} &
        \includegraphics[width=0.14\linewidth]{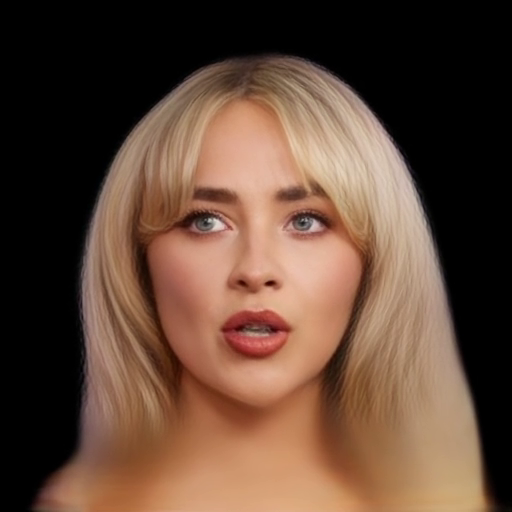} \\
        
        \includegraphics[width=0.15\linewidth]{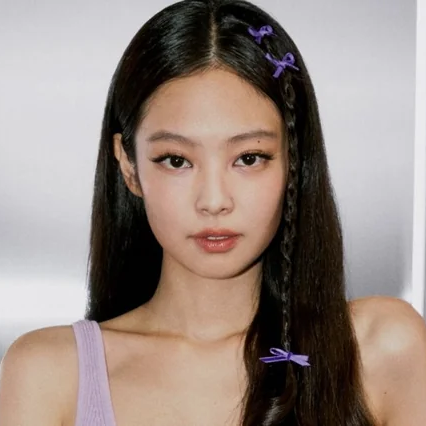} &
        \includegraphics[width=0.14\linewidth]{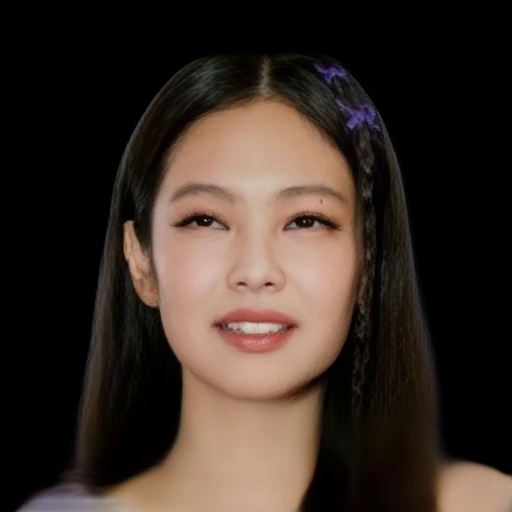} &
        \includegraphics[width=0.14\linewidth]{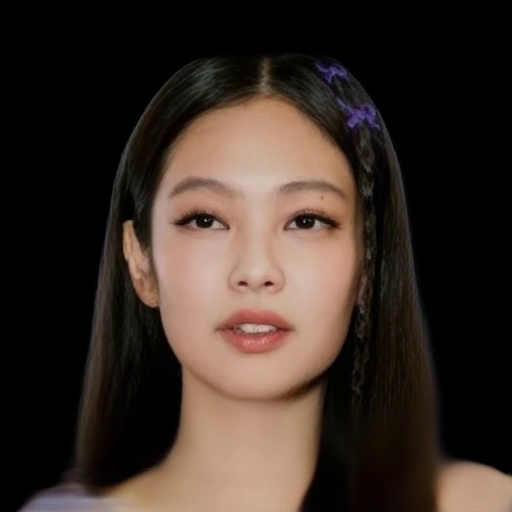} &
        \includegraphics[width=0.14\linewidth]{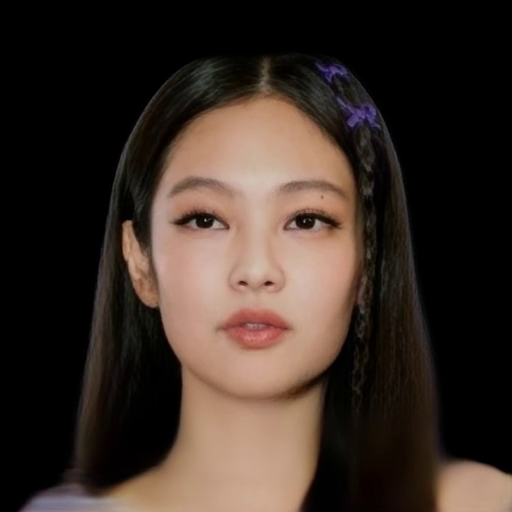} &
        \includegraphics[width=0.14\linewidth]{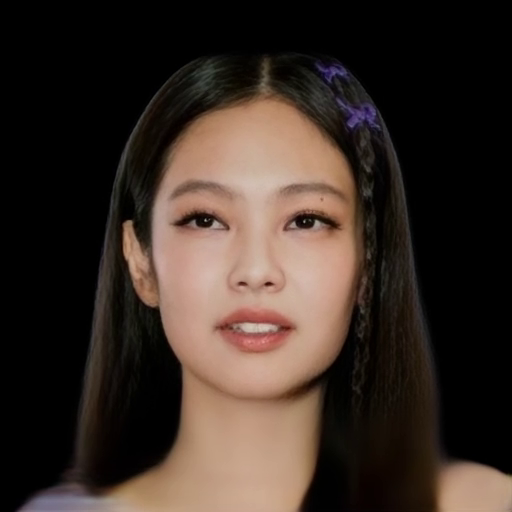} &
        \includegraphics[width=0.14\linewidth]{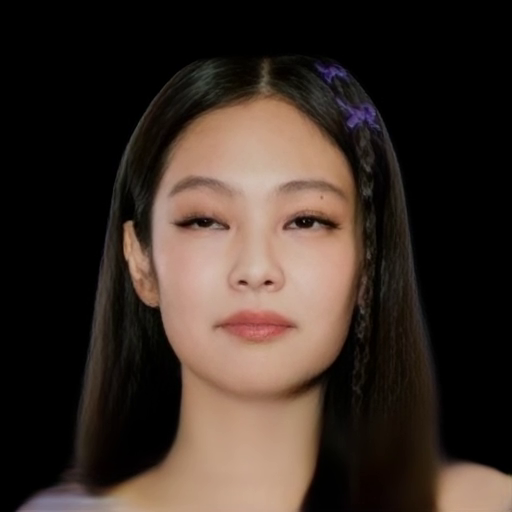} \\
    \end{tabular}
    }
    \caption{Qualitative cross-audio generation results across multiple identities. The left column shows the reference image used by the frozen one-shot Gaussian avatar renderer, and the remaining columns show sampled generated frames driven by audio from a different utterance or sequence.}
    \label{fig:qualitative_frames}
\end{figure*}

To provide explicit synchronization supervision, we adopt a lip-sync consistency loss inspired by prior work~\cite{prajwal2020lip}. Specifically, we employ a synchronization network that evaluates the alignment between rendered video frames and corresponding audio segments. During Stage~2 training, the synchronization network remains fixed and is used only to compute synchronization supervision.

Let $\mathcal{S}(\cdot)$ denote the pretrained synchronization network. Given rendered frames $\mathbf{V}$ and input audio $\mathbf{A}$, the synchronization loss is defined as:
\begin{equation}
\mathcal{L}_{\text{sync}}
=
1 -
\mathcal{S}(\mathbf{V}, \mathbf{A}).
\end{equation}
In addition, we apply a rendering-guided reconstruction loss to encourage accurate refinement in visually important regions. Specifically, we leverage the alpha map produced by the renderer to focus reconstruction supervision on the rendered avatar region rather than the background:
\begin{equation}
\mathcal{L}_{\text{mask}}
=
\|
\alpha
\odot
(\tilde{I} - I^{*})
\|_2^2.
\end{equation}
The overall refinement objective combines synchronization and rendering-guided supervision:
\begin{equation}
\mathcal{L}_{\text{AVSM}}
=
\lambda_{\text{sync}}
\mathcal{L}_{\text{sync}}
+
\lambda_{\text{mask}}
\mathcal{L}_{\text{mask}}.
\end{equation}

\begin{figure*}[t]
    \centering
    \setlength{\tabcolsep}{2pt}
    \renewcommand{\arraystretch}{0}
    \newcommand{\imgw}{0.18\textwidth} 

    \begin{minipage}[t]{0.49\textwidth}
        \centering
        \begin{tabular}{ccccc}
             Ref. & GT & SadTalker & Ditto & Ours \\[2pt]

            \multirow{4}{*}{\includegraphics[width=\imgw]{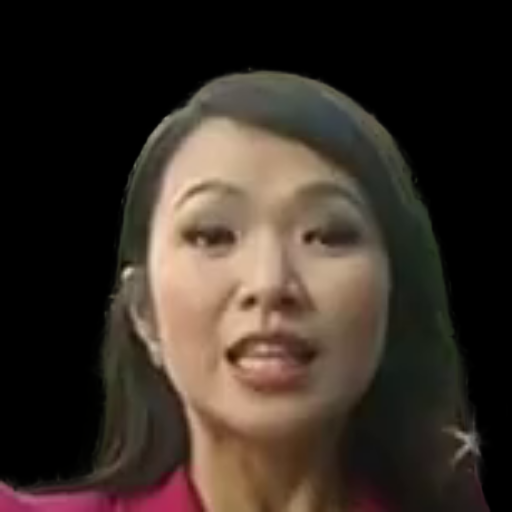}} &
            \includegraphics[width=\imgw]{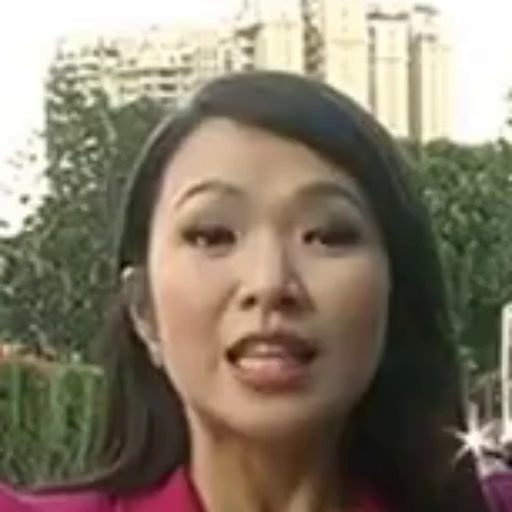} &
            \includegraphics[width=\imgw]{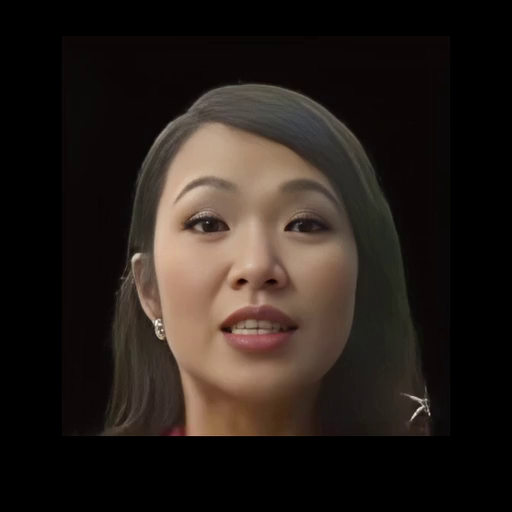} &
            \includegraphics[width=\imgw]{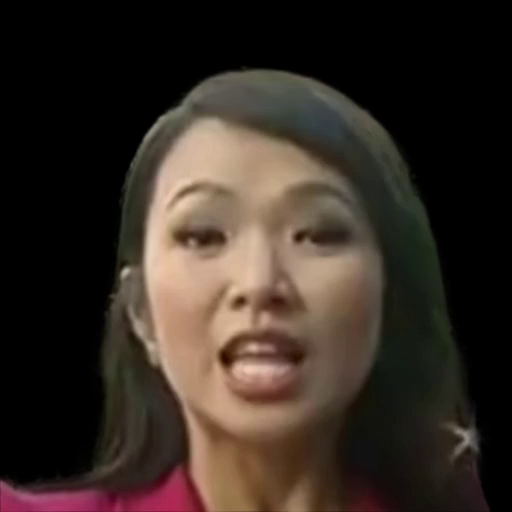} &
            \includegraphics[width=\imgw]{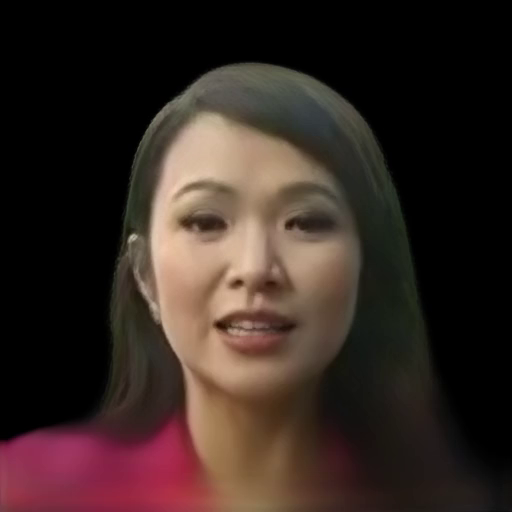} \\

            &
            \includegraphics[width=\imgw]{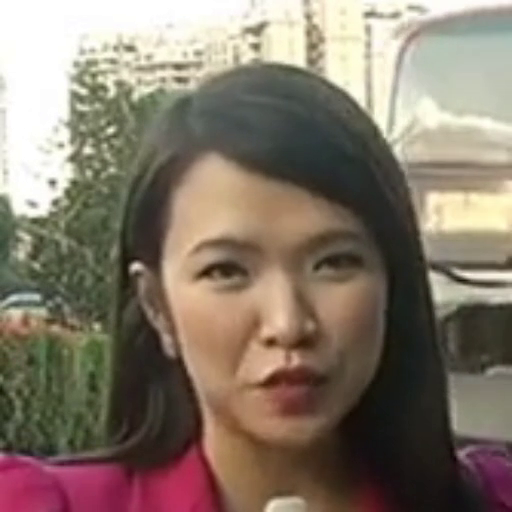} &
            \includegraphics[width=\imgw]{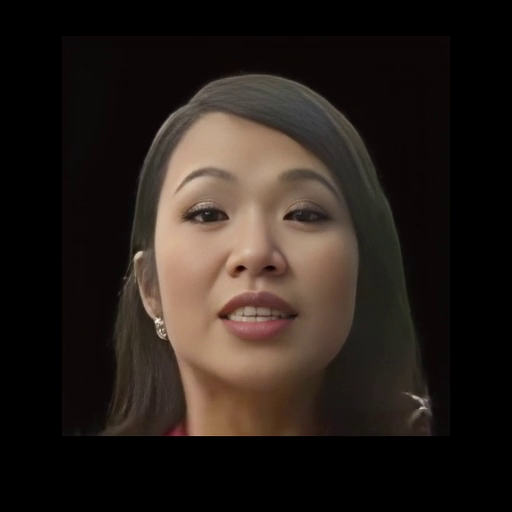} &
            \includegraphics[width=\imgw]{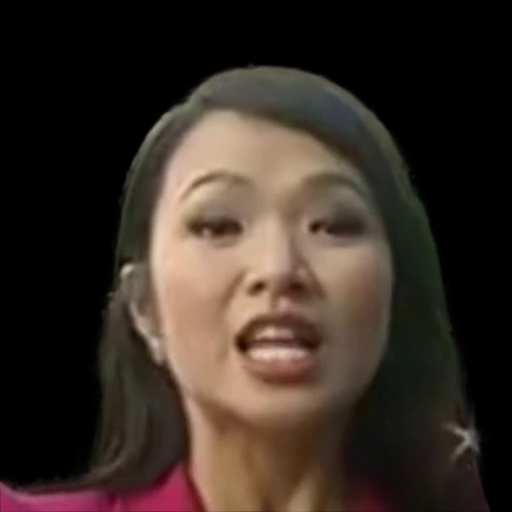} &
            \includegraphics[width=\imgw]{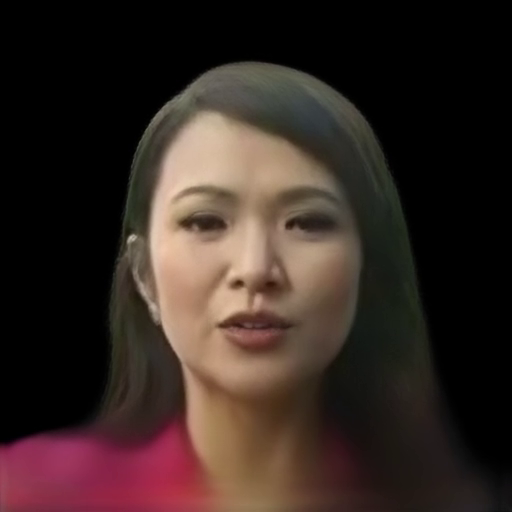} \\

            &
            \includegraphics[width=\imgw]{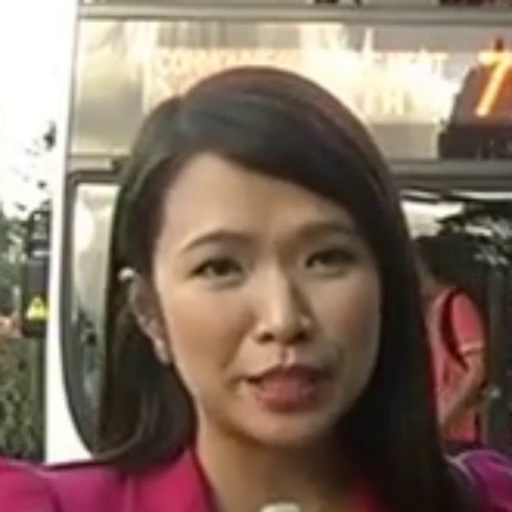} &
            \includegraphics[width=\imgw]{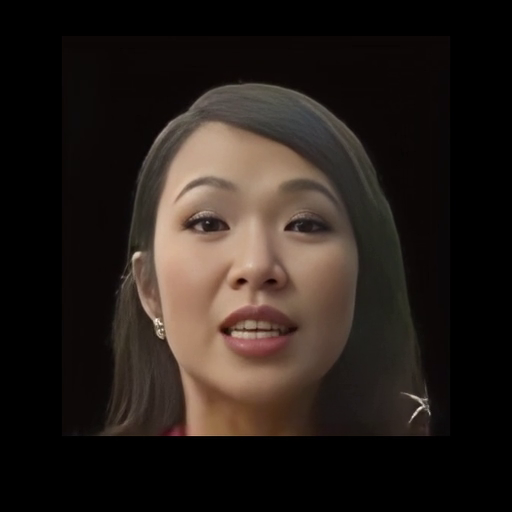} &
            \includegraphics[width=\imgw]{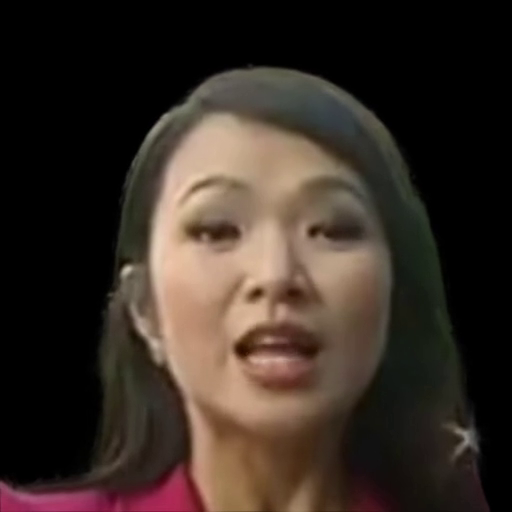} &
            \includegraphics[width=\imgw]{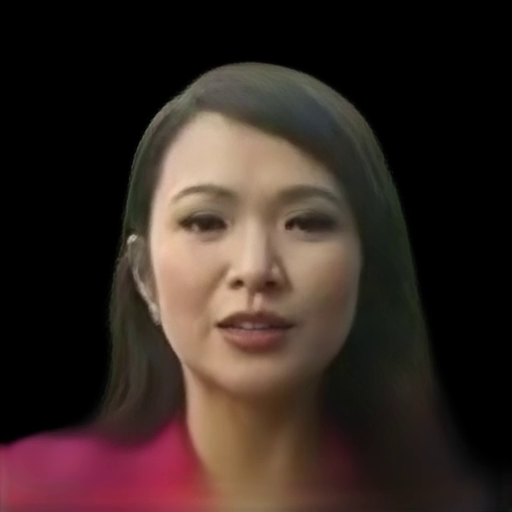} \\

            &
            \includegraphics[width=\imgw]{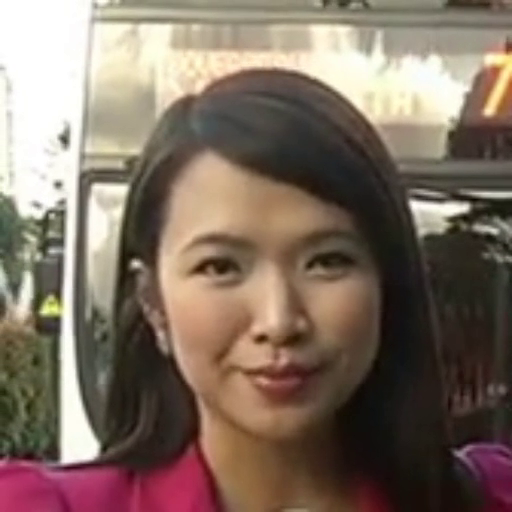} &
            \includegraphics[width=\imgw]{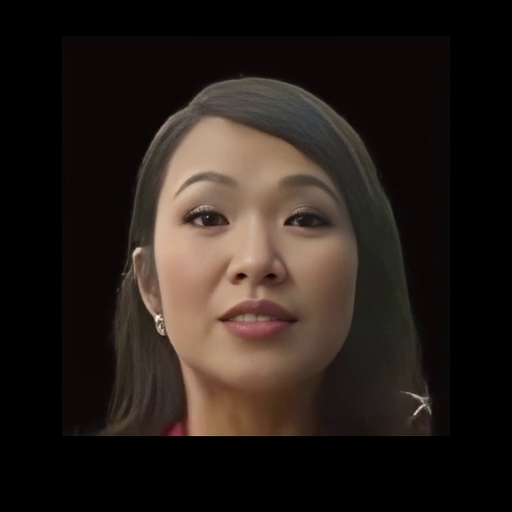} &
            \includegraphics[width=\imgw]{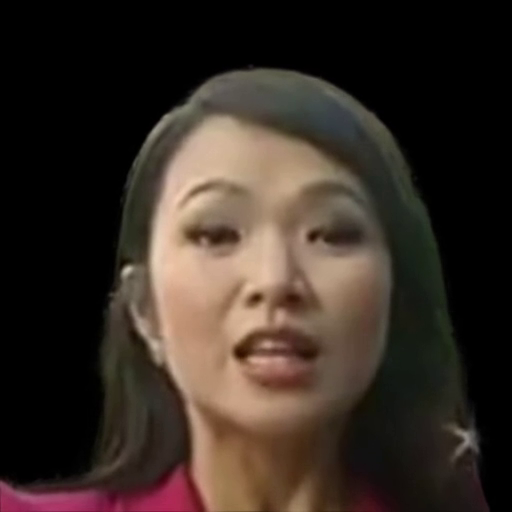} &
            \includegraphics[width=\imgw]{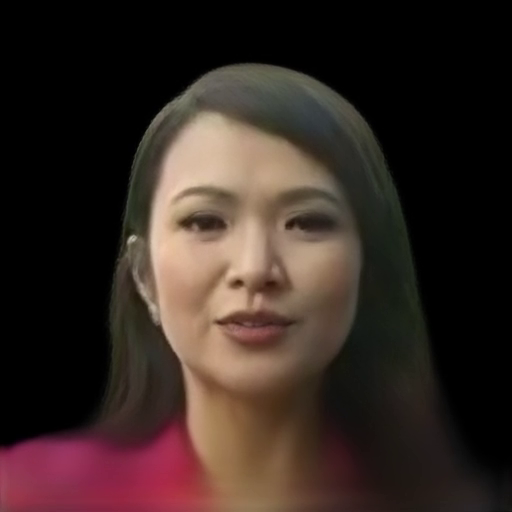} \\

        \end{tabular}

        \vspace{2mm}
        \small (a) Sample 1
    \end{minipage}
    \hfill
    \begin{minipage}[t]{0.49\textwidth}
        \centering
        \begin{tabular}{ccccc}
            Ref. & GT & SadTalker & Ditto & Ours \\[2pt]

            \multirow{4}{*}{\includegraphics[width=\imgw]{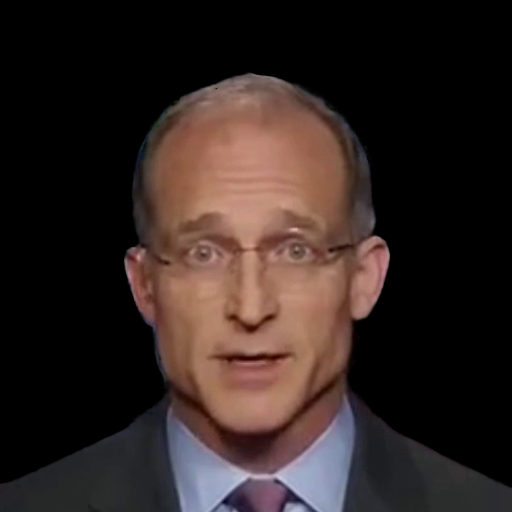}} &
            \includegraphics[width=\imgw]{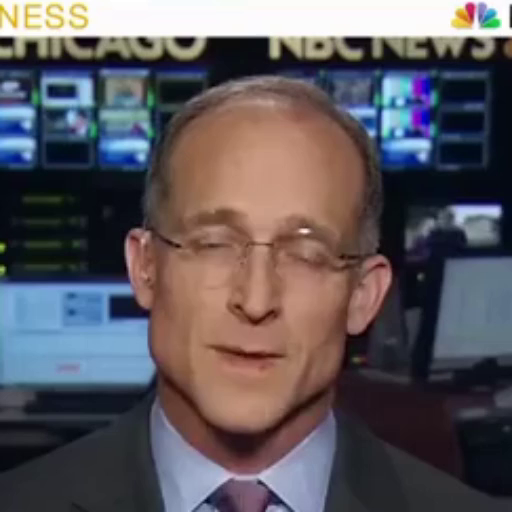} &
            \includegraphics[width=\imgw]{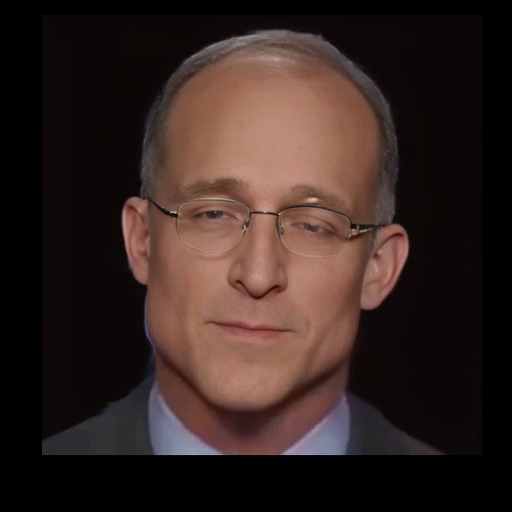} &
            \includegraphics[width=\imgw]{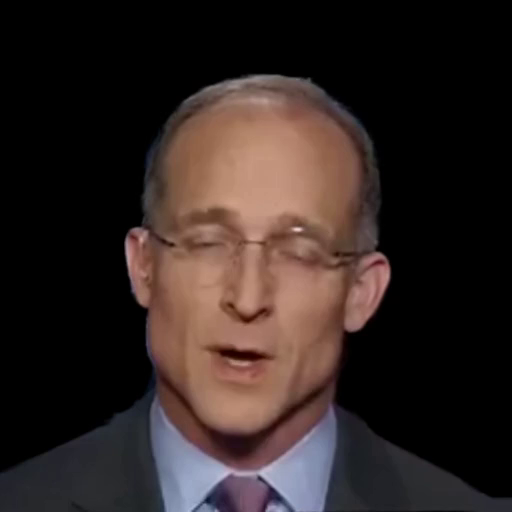} &
            \includegraphics[width=\imgw]{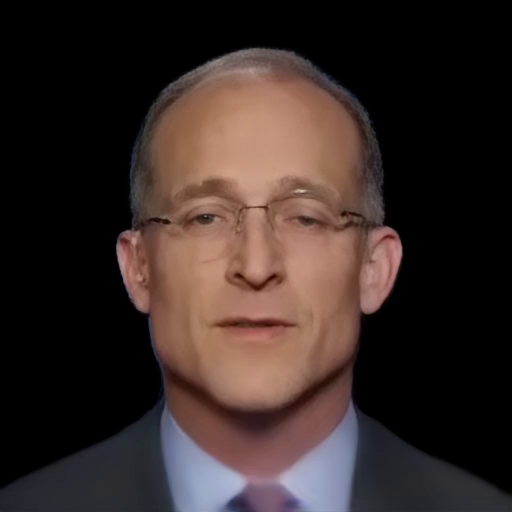} \\

            &
            \includegraphics[width=\imgw]{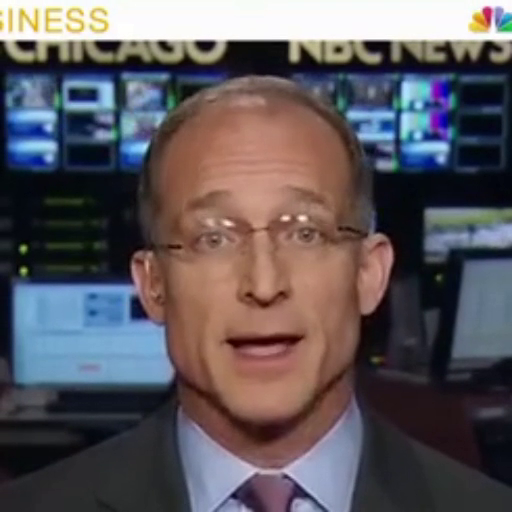} &
            \includegraphics[width=\imgw]{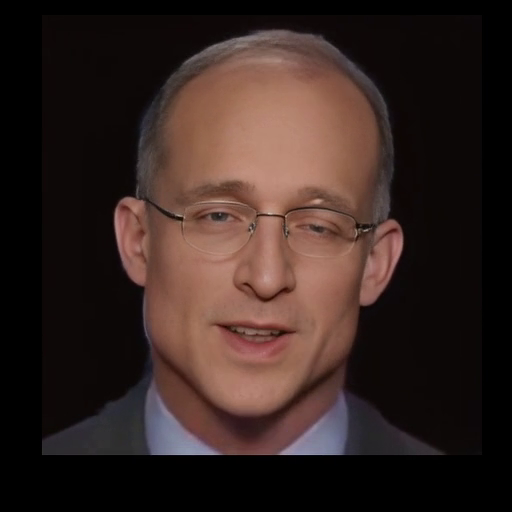} &
            \includegraphics[width=\imgw]{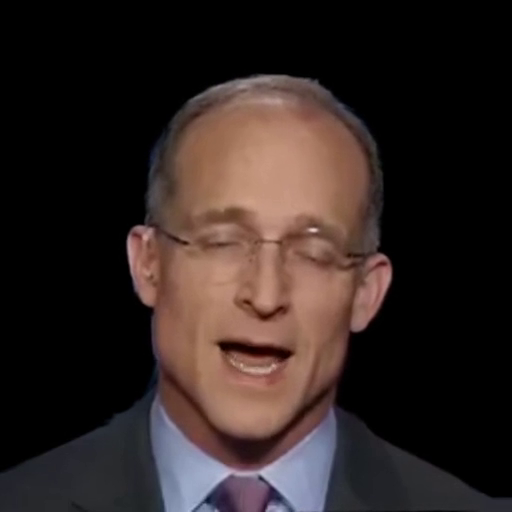} &
            \includegraphics[width=\imgw]{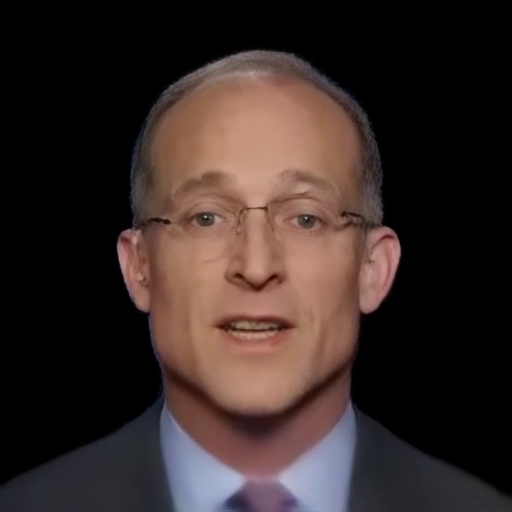} \\

            &
            \includegraphics[width=\imgw]{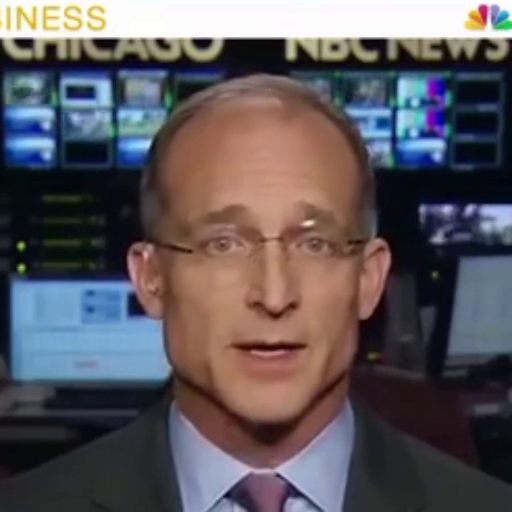} &
            \includegraphics[width=\imgw]{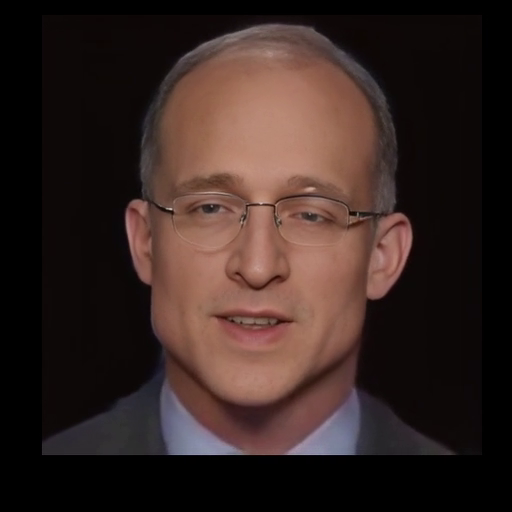} &
            \includegraphics[width=\imgw]{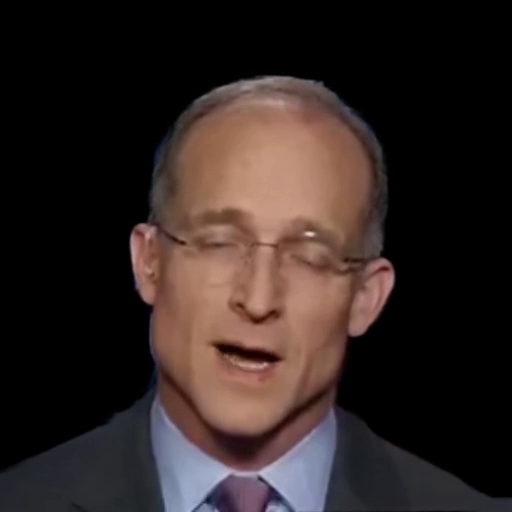} &
            \includegraphics[width=\imgw]{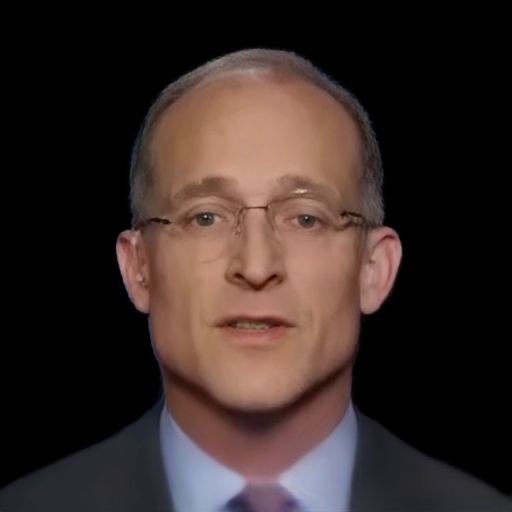} \\

            &
            \includegraphics[width=\imgw]{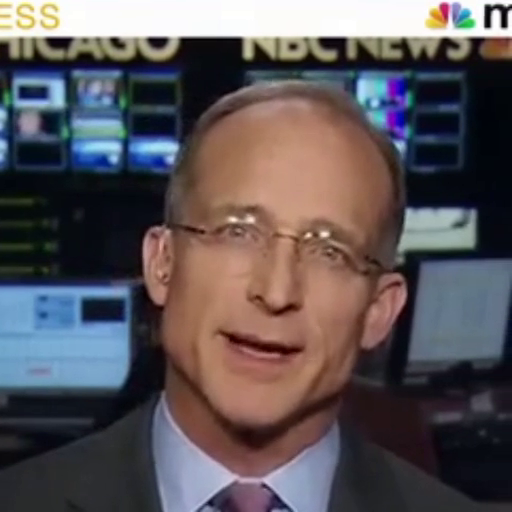} &
            \includegraphics[width=\imgw]{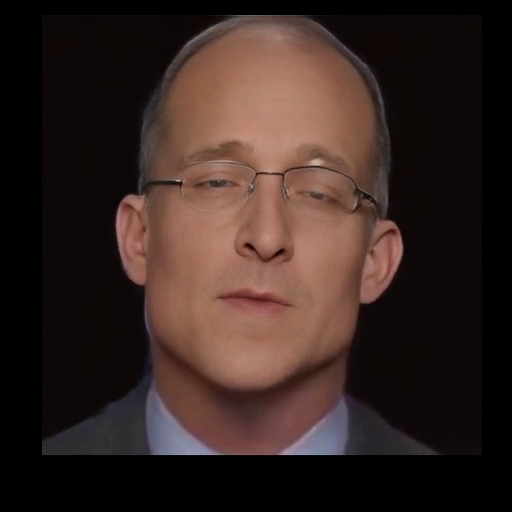} &
            \includegraphics[width=\imgw]{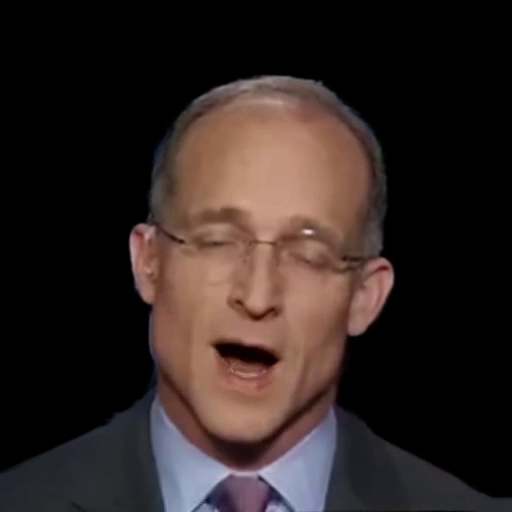} &
            \includegraphics[width=\imgw]{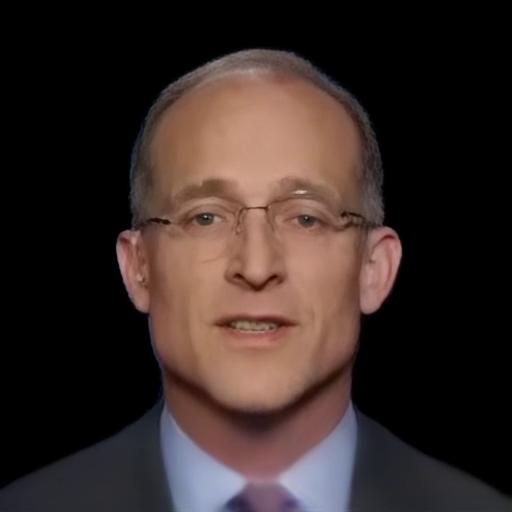} \\
        \end{tabular}

        \vspace{2mm}
        \small (b) Sample 2
    \end{minipage}

    \caption{Qualitative comparison on two test samples. For each sample, we show the reference portrait, the ground-truth target frames, and the corresponding generated frames from different methods.}
    \label{fig:qualitative_self_recon}
\end{figure*}

\section{Experiments}
\label{sec:exp}

\subsection{Experimental Setup}

\textbf{Datasets.}
We train both the streaming audio-to-FLAME (SA2F) module and the audio-visual synchronization module on the TalkVid dataset~\cite{chen2025talkvidlargescalediversifieddataset}, which contains high-quality talking head videos spanning a wide diversity of subjects and speaking styles. We restrict training to videos labeled as English to maintain consistency between the speech content distribution and the pretrained audio representation used by the streaming audio encoder. The selected clips are split by subject into disjoint training, validation, and test sets (509/56/63 subjects, 5,678/606/620 clips, 39.0/5.7/4.2 hours). For evaluation, we conduct testing on the FaceForensics++ dataset~\cite{roessler2019faceforensicspp}.

We use the 3DMM tracker from GAGAvatar~\cite{chu2024generalizable} to obtain per-frame FLAME parameters and camera transformations, along with cropped face videos resized to $512\times512$ resolution while preserving the background. The video frames are resampled to 25\,fps and the audio is resampled to 16\,kHz. During training, we use the first available face in the video as the reference image $v$. During evaluation, we automatically select the reference image based on head visibility, head pose, eye openness, mouth closure, and image sharpness. The same reference images are used for all methods.

During training data preprocessing, for frames where a face is not detected, we fill the missing frames using linear interpolation between neighboring valid frames to maintain temporal continuity. The tracked FLAME parameters and camera transformations are further temporally smoothed to reduce jitter, followed by interpolation to handle missing estimates. No temporal smoothing is applied during streaming inference.

\textbf{Implementation Details.}
Audio is sampled at 16\,kHz. For training the SA2F module, we use input audio segments of length 48{,}000 samples, corresponding to 3 seconds. The predicted motion is generated at 25\,Hz. For training the AVSM, we use 3\,s audio segments, which provide context for the frozen SA2F. Within each segment, a randomly selected 5-frame (200\,ms) window is refined, rendered, and passed to the fixed lip-sync supervision network. We pretrained the synchronization network 
following the training protocol of Wav2Lip~\cite{prajwal2020lip} 
using the LRS2 dataset.

At inference time, the proposed model predicts speech-driven facial FLAME parameters from audio, such as expression and jaw motion, but does not explicitly estimate camera transformation. Unless otherwise specified, we render the predicted FLAME trajectory using a neutral front-facing camera transformation. During free-viewpoint or multi-view rendering, camera transformations can be specified externally by the user. Each target identity is specified by a single reference image provided to the frozen one-shot Gaussian avatar renderer, without subject-specific optimization or fine-tuning of SA2F, AVSM, or the renderer.

Both modules are optimized using AdamW with a learning rate of $1\times10^{-4}$ and weight decay of $1\times10^{-2}$. For AVSM training, we set $\lambda_{\text{sync}}=1$ and $\lambda_{\text{mask}}=700$. Training is performed on two NVIDIA RTX 4090 GPUs.

\textbf{Baselines.}
We compare our method against open-source audio-driven face animation approaches spanning different modeling paradigms. The baseline most closely related to our streaming setting is Ditto, a diffusion-based 2D portrait animation framework designed for streaming and real-time audio-driven generation~\cite{li2025ditto}. We also compare against SadTalker~\cite{zhang2023sadtalker}, a widely used motion-based talking head generation approach that predicts intermediate 3D facial motion coefficients from speech and drives portrait animation through a motion-aware rendering framework. In contrast to our method and Ditto, SadTalker does not explicitly support streaming inference. Therefore, we evaluate SadTalker in an offline manner by providing the full audio sequence as input. GaussianTalker~\cite{cho2024gaussiantalker} and GaussianHeadTalk~\cite{agarwal2026gaussianheadtalk} are included in Table~\ref{tab:method_overview}, but not in the quantitative comparison because they require target-person video to construct person-specific Gaussian avatars, whereas RenderSync uses only a single reference image without subject-specific retraining.

\textbf{Evaluation Metrics.} We evaluate visual fidelity, audio-visual synchronization, and streaming efficiency. For visual reconstruction quality, we compute peak signal-to-noise ratio (PSNR), structural similarity (SSIM), and learned perceptual image patch similarity (LPIPS) with the AlexNet backbone~\cite{zhang2018perceptual} between generated and ground-truth frames. Because methods differ in head motion and framing, we additionally compute these metrics on mouth crops aligned per frame to the ground truth using a similarity transform estimated from eye and nose landmarks. To assess audio-visual synchronization, we use the SyncNet confidence (LSE-C) and distance (LSE-D) scores~\cite{Chung16a}, which measure the consistency between lip motion and speech signals. This SyncNet is distinct from the synchronization network used to train AVSM. Finally, to evaluate streaming performance, we measure end-to-end latency and real-time factor (RTF). For streaming evaluation, audio is processed sequentially in 40\,ms chunks, with no future audio beyond the configured look-ahead. Latency is measured from the arrival of an audio chunk to the output of the corresponding rendered frame, and includes the chunk duration, the look-ahead, and all computation including rendering. RTF is defined as the ratio between total processing time and output duration.

\subsection{Results}
Figure~\ref{fig:qualitative_frames} shows qualitative cross-audio generation results across multiple identities. For each example, the target identity is specified by a single reference image, while the driving audio can come from a different utterance or sequence.  These results demonstrate that RenderSync decouples audio-driven FLAME motion prediction from identity rendering: SA2F and AVSM predict speech motion from the driving audio, and the frozen one-shot Gaussian renderer synthesizes identity-specific talking-head frames from the reference image.

\subsubsection{Self-driven Reconstruction.}
We first evaluate reconstruction fidelity and audio-visual synchronization in the self-driven setting, where each method is driven by the original audio of the target video. Figure~\ref{fig:qualitative_self_recon} presents qualitative comparisons, and Table~\ref{tab:main_table} summarizes quantitative results on FaceForensics++. Full-frame metrics compare frames pixel by pixel, so they can be sensitive to head pose and gaze, which audio cannot determine. By default, we render our method with a fixed frontal camera without any ground-truth pose, as for the baselines. Since our framework provides explicit control over the rendering viewpoint and facial motion, we also report a diagnostic setting, \textit{+GT pose}, in which our method is rendered using the ground-truth head pose (the $3{\times}4$ camera transformation) and eye pose obtained from facial tracking. This setting allows us to better distinguish reconstruction errors caused by pose mismatch from those caused by speech-driven facial motion prediction. The mouth, expression and eyelids are still predicted from audio. Unless otherwise stated, \textit{Ours} uses a look-ahead of 200\,ms.

\begin{table}[ht]
\centering
\caption{Self-driven reconstruction on FaceForensics++. \textit{+GT pose}: rendered with the ground-truth head and eye pose (diagnostic, not ranked). Best in \textbf{bold}, second \underline{underlined}.}
\label{tab:main_table}
\setlength{\tabcolsep}{3pt}
\resizebox{\linewidth}{!}{%
\begin{tabular}{lccccc}
\toprule
Method & PSNR$\uparrow$ & SSIM$\uparrow$ & LPIPS$\downarrow$ & LSE-C$\uparrow$ & LSE-D$\downarrow$ \\
\midrule
GT                 & --    & --    & --    & 7.63 & 7.55 \\
\midrule
SadTalker          & \textbf{19.14} & \textbf{0.72} & \textbf{0.22} & \underline{7.83} & \underline{7.36} \\
Ditto              & \underline{19.09} & \underline{0.72} & \underline{0.22} & 7.16 & 8.18 \\
Ours (-AVSM)       & 17.22 & 0.68 & 0.30 & 4.38 & 10.31 \\
Ours               & 17.18 & 0.68  & 0.30  & \textbf{8.59} & \textbf{6.83} \\
\midrule
\textit{+GT pose (-AVSM)} & 23.65 & 0.83 & 0.14 & 4.16 & 10.13 \\
\textit{+GT pose}         & 24.07 & 0.83 & 0.14 & 8.11 & 7.06 \\
\bottomrule
\end{tabular}}
\end{table}

Among the baselines, SadTalker obtains a higher LSE-C (7.83) and lower LSE-D (7.36) than Ditto (7.16 / 8.18), while both achieve comparable full-frame 
reconstruction scores. Compared with Ours (-AVSM), AVSM substantially improves LSE-C from 4.38 to 8.59 
and reduces LSE-D from 10.31 to 6.83, achieving the best synchronization scores among the evaluated methods 
while maintaining comparable full-frame reconstruction quality to Ours (-AVSM). Note that SadTalker processes 
the full audio sequence offline, while Ditto and our method run in streaming mode. Under the diagnostic 
\textit{+GT pose} setting, our method achieves substantially better reconstruction scores, suggesting that a considerable portion of the reconstruction error is associated with head and eye pose mismatch rather than speech-driven facial motion alone.

To directly evaluate mouth-shape accuracy, we compute mouth-region metrics in Table~\ref{tab:mouth_metrics}. Since the baselines synthesize video in the 2D image domain and generate their own head motion, pixel-level comparisons are sensitive to head pose. We therefore align every frame of every video, including the ground truth, before cropping. We detect 68-point facial landmarks and align every frame to the median ground-truth face of the clip with a similarity transform fitted on the eyes and nose, which stay relatively fixed during speech, and then crop the same mouth region for all methods. This compensates for differences in head position, scale and in-plane rotation, but not for out-of-plane head rotation. The \textit{+GT pose} setting accounts for the latter by using the ground-truth head pose.

\begin{table}[h]
\centering
\caption{Mouth-region metrics on aligned crops.}
\label{tab:mouth_metrics}
\setlength{\tabcolsep}{4pt}
\resizebox{0.75\linewidth}{!}{%
\begin{tabular}{lccc}
\toprule
Method & PSNR$\uparrow$ & SSIM$\uparrow$ & LPIPS$\downarrow$ \\
\midrule
SadTalker          & \textbf{21.79} & \textbf{0.72} & \textbf{0.14} \\
Ditto              & 20.94 & \underline{0.70} & \underline{0.15} \\
Ours (-AVSM)       & 20.66 & 0.68 & 0.17  \\
Ours               & \underline{20.96} & 0.69  & 0.17  \\
\midrule
\textit{+GT pose (-AVSM)} & 23.74 & 0.77 & 0.13 \\
\textit{+GT pose}         & 23.89 & 0.77 & 0.12 \\
\bottomrule
\end{tabular}}
\end{table}

Compared with full-frame reconstruction, the gap between our method and the baselines is smaller in the mouth region. AVSM further improves mouth-region PSNR and SSIM while maintaining comparable LPIPS. The reconstruction scores further improve under the diagnostic \textit{+GT pose} setting, suggesting that pose differences can still affect the mouth-region metrics even after landmark-based alignment.

\subsubsection{Streaming Performance}
Table~\ref{tab:streaming} reports latency and real-time factor (RTF) on one RTX 4090. We feed audio in real time and measure latency as the time from the arrival of a frame's audio to its rendered output (p95 over frames). Our model outputs one frame for every 40\,ms of audio, so its latency is this 40\,ms, plus the look-ahead (LA), plus the compute of one step. A step takes about 32\,ms (at LA\,0: audio encoder 9.9, SA2F 4.6, AVSM 2.1, rendering 13.9, other 1.2\,ms), so AVSM adds only 2.1\,ms. The look-ahead variants have the same compute, so their extra latency comes only from the look-ahead, and the first frame is shown as quickly as in steady state. Ditto, in contrast, generates motion in batches of 10 frames and finalizes a batch only after receiving the audio of the next one, so each frame waits for 480--840\,ms of future audio. SadTalker is offline and needs the whole utterance before producing any frame. Our main model (LA\,200) has $3.6\times$ lower latency than Ditto (272 vs.\ 982\,ms), and LA\,0 reduces it to 72\,ms ($13.6\times$), at a similar RTF (0.80 and 0.79 vs.\ 0.68). Ditto's slightly higher throughput comes from generating 10 frames at a time, the same batching that causes its long look-ahead.

\begin{table}[ht]
\caption{Streaming performance on one RTX 4090 (25\,fps). Latency: p95 from the arrival of a frame's audio to its rendered output. RTF: processing time / audio duration.}
\label{tab:streaming}
\centering
\small
\setlength{\tabcolsep}{4pt}
\begin{tabular}{@{}lccccc@{}}
\toprule
 & \multicolumn{3}{c}{Latency (ms) $\downarrow$} & \multicolumn{2}{c}{RTF $\downarrow$} \\
\cmidrule(lr){2-4}\cmidrule(l){5-6}
Method & LA & Compute & Total & Motion & +Render \\
\midrule
SadTalker      & \multicolumn{3}{c}{offline} & 0.032   & 2.35 \\
Ditto          & 480--840 & --   & 982       & --   & \textbf{0.68} \\
\midrule
Ours (LA\,0)   & 0   & 31.6 & \textbf{72} & 0.41 & \underline{0.79} \\
Ours (LA\,80)  & 80  & 32.5 & \underline{154} & 0.42 & 0.80 \\
Ours (LA\,200) & 200 & 31.8 & 272 & 0.42 & 0.80 \\
\bottomrule
\end{tabular}
\end{table}

\subsubsection{Ablation Study}

Table~\ref{tab:ablation} analyzes the design of AVSM using SA2F with a 200\,ms look-ahead. We separately remove each training loss (\textit{w/o} $\mathcal{L}_{\text{sync}}$, \textit{w/o} $\mathcal{L}_{\text{mask}}$) and directly fine-tune SA2F using the same losses instead of adding AVSM (\textit{fine-tune SA2F}).

Removing $\mathcal{L}_{\text{sync}}$ substantially degrades LSE-C and LSE-D, demonstrating the importance of explicit synchronization supervision. Removing $\mathcal{L}_{\text{mask}}$ maintains a high LSE-C but leads to poorer mouth-region reconstruction and a higher LSE-D. These results suggest that the two losses provide complementary supervision for audio-visual synchronization and mouth reconstruction. Directly fine-tuning SA2F with the same losses also substantially improves synchronization over SA2F alone. However, the proposed residual refinement achieves better LSE-C, LSE-D, PSNR, and LPIPS than direct fine-tuning, suggesting that separating the initial motion prediction from renderer-guided refinement is beneficial. Overall, the full model provides the best balance between audio-visual synchronization and mouth-region reconstruction.

\begin{table}[ht]
\centering
\caption{Ablation of AVSM on FaceForensics++ (frontal camera). All variants are initialized from the same pretrained 
SA2F (LA 200\,ms). Fine-tune SA2F uses the same losses, data and schedule as AVSM.}
\label{tab:ablation}
\setlength{\tabcolsep}{4pt}
\resizebox{\linewidth}{!}{%
\begin{tabular}{lccccc}
\toprule
 &  &  & \multicolumn{3}{c}{Mouth region} \\
\cmidrule(l){4-6}
Variant & LSE-C$\uparrow$ & LSE-D$\downarrow$ & PSNR$\uparrow$ & SSIM$\uparrow$ & LPIPS$\downarrow$ \\
\midrule
SA2F only (-AVSM)            & 4.38 & 10.31 & 20.66 & 0.68 & \underline{0.17} \\
Fine-tune SA2F (no AVSM)     & 8.22 &  \underline{7.28} & 20.78 & 0.69 & 0.18 \\
\midrule
AVSM w/o $\mathcal{L}_{\text{sync}}$ & 2.50 & 13.35 & \underline{20.78} & \underline{0.69} & 0.19 \\
AVSM w/o $\mathcal{L}_{\text{mask}}$ & \textbf{8.64} & 7.42 & 20.20 & 0.66 & 0.19 \\
\midrule
\textbf{Full (Ours)}         & \underline{8.59} & \textbf{6.83} & \textbf{20.96} & \textbf{0.69} & \textbf{0.17} \\
\bottomrule
\end{tabular}}
\end{table}

Table~\ref{tab:lookahead} shows the effect of look-ahead with and without AVSM. AVSM consistently improves LSE-C and LSE-D with only 2--3\,ms of extra latency. Even without look-ahead, the model with AVSM outperforms all configurations without AVSM. While 80\,ms of look-ahead gives a better synchronization score, 200\,ms gives smoother motion that is closest to the ground truth (jitter 1.30 vs.\ 1.41 at 80\,ms). Jitter is measured as the frame-to-frame acceleration of the predicted FLAME jaw pose, divided by that of the ground-truth tracking. Therefore, we use 200\,ms by default and 80\,ms as a lower-latency option.

\begin{table}[ht]
\centering
\caption{Effect of look-ahead (LA) with and without AVSM; LA and latency in ms. Jitter: FLAME jaw-pose acceleration relative to the ground-truth tracking (1 = ground truth; $>1$ jerkier; $<1$ over-smoothed).}
\label{tab:lookahead}
\setlength{\tabcolsep}{3pt}
\begin{tabular}{lccccc}
\toprule
LA & AVSM & LSE-C$\uparrow$ & LSE-D$\downarrow$ & Jitter$\rightarrow1$ & Latency $\downarrow$ \\
\midrule
0   &            & 3.57 & 10.85 & \underline{0.64} & \textbf{70} \\
0   & \checkmark & 8.04 & 7.57 & 1.73 & \underline{72} \\
80  &            & 4.85 & 9.74 &  0.45 & 151 \\
80  & \checkmark & \textbf{9.02} & \textbf{6.60} & 1.41 & 154 \\
200 &            & 4.38 & 10.31 & 0.31 & 270 \\
200 & \checkmark & \underline{8.59} & \underline{6.83} & \textbf{1.30} & 272 \\
\bottomrule
\end{tabular}
\end{table}

\subsubsection{Multi-view Inference}
\begin{figure}[h]
    \centering
    \includegraphics[width=0.6\linewidth]{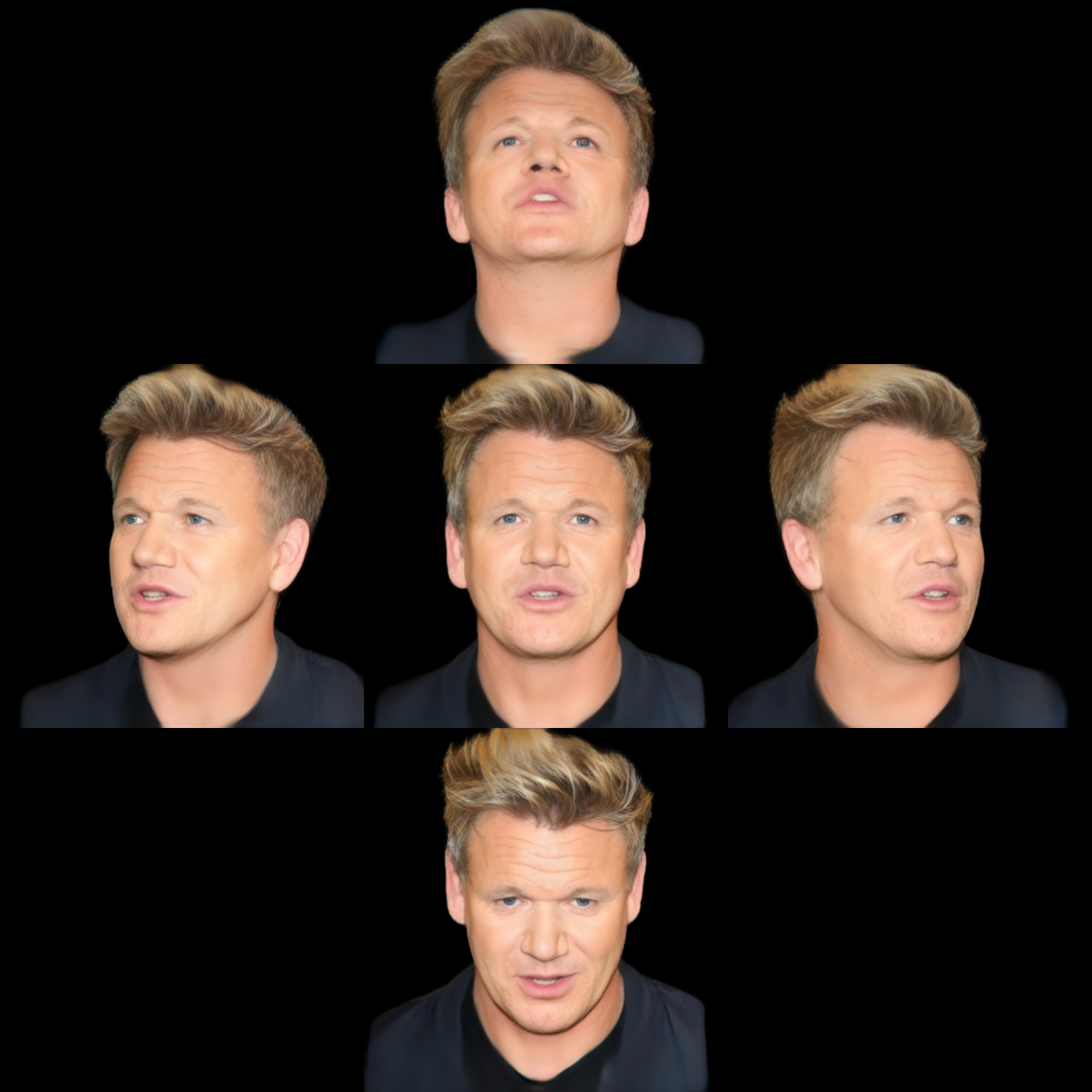}
    \caption{Multi-view synthesis results generated from a single reference portrait.}
    \label{fig:multi-view}
\end{figure}

Figure~\ref{fig:multi-view} demonstrates multi-view rendering from the same predicted FLAME trajectory, highlighting the viewpoint controllability of RenderSync without additional motion-model retraining. We evaluate this capability qualitatively because FaceForensics++ does not provide synchronized multi-view ground truth.
\section{Discussion}
\textbf{Renderer-guided refinement in FLAME space.} The tracked FLAME trajectories used for training may contain errors that become visually noticeable after rendering, especially around the lips and jaw. While SA2F learns to match these trajectories, AVSM refines them using rendering-based supervision. Our ablation results suggest that synchronization and masked reconstruction losses provide complementary supervision, and that separating parametric motion prediction from renderer-guided refinement is beneficial.

\textbf{Streaming constraints and articulation tradeoffs.} Near-future phonetic context can help model coarticulation but increases response latency. Our results show that AVSM remains effective without look-ahead, while a short look-ahead can further improve synchronization. However, detailed mouth shapes, such as fully closed lips and rounded mouth shapes, remain challenging. This suggests that synchronization metrics alone do not fully capture mouth-shape accuracy. Future work could explore phoneme-aware supervision and longer historical context without introducing additional look-ahead.

\textbf{Limitations and future directions.}
The final animation quality depends on the frozen one-shot Gaussian avatar renderer, and its artifacts may propagate to the synthesized video. Our framework does not explicitly model head motion or fine-grained gaze behavior. Furthermore, our quantitative evaluation primarily considers self-driven reconstruction, where paired ground-truth frames are available. A human perceptual study would provide complementary evidence for perceived naturalness, identity preservation, and articulation realism, particularly in cross-audio and multi-view settings.
\section{Conclusion}
We presented RenderSync, a geometry-aware streaming framework for audio-driven facial animation that couples parametric motion prediction with renderer-guided refinement. By representing motion in a FLAME-based geometric space and leveraging rendering feedback as an implicit constraint, our approach substantially improves audio-visual synchronization while providing modest improvements in mouth-region reconstruction under streaming constraints. The proposed method operates in real time and supports modular integration with pretrained 3D Gaussian avatar renderers, enabling low-latency avatar animation with an explicit, controllable 3D motion interface. Our results demonstrate that combining explicit geometric modeling with rendering-guided supervision is a promising direction for streaming facial animation, offering both interpretability and improved audio-visual alignment with minimal additional latency.
{
    \small
    \bibliographystyle{ieeenat_fullname}
    \bibliography{main}
}


\end{document}